\pdfoutput=1
\documentclass[10pt,a4paper]{article}

\usepackage[T1]{fontenc}
\usepackage[utf8]{inputenc}
\usepackage{lmodern}
\usepackage{microtype}
\usepackage[margin=2.3cm]{geometry}
\usepackage{amsmath,amssymb}
\usepackage{graphicx}
\usepackage{booktabs,tabularx,multirow}
\usepackage{array}
\usepackage[table]{xcolor}
\usepackage{enumitem}
\usepackage{caption}
\usepackage{float}
\usepackage[section]{placeins}
\usepackage[most]{tcolorbox}
\usepackage{tikz}
\usepackage{authblk}
\usepackage[numbers,sort&compress]{natbib}
\usepackage{xurl}
\usepackage[colorlinks=true,linkcolor=blue!50!black,citecolor=green!40!black,urlcolor=blue!60!black,linktoc=all,bookmarksnumbered=true]{hyperref}

\hypersetup{
  pdftitle={A Self-Learning Logical World Model for Hyperspectral Image Analysis: System Design and Initial Results},
  pdfauthor={Jee Eun Kim et al.},
  pdfsubject={Technical report},
  pdfkeywords={world model, hyperspectral imaging, scene graph, first-order logic, Markov logic network, vision-language model, self-improvement}
}

\setlist{nosep,leftmargin=*}

\DeclareRobustCommand{\tagproxy}{\textit{(preliminary)}}

\DeclareRobustCommand{\tagdesign}{\textit{(planned)}}

\newcommand{\tcore}{\textsf{\small implemented}}
\newcommand{\tsmall}{\textsf{\small partially implemented}}
\newcommand{\troad}{\textsf{\small planned}}

\newcounter{algo}
\renewcommand{\thealgo}{\arabic{algo}}
\newenvironment{algobox}[2][]{%
  \refstepcounter{algo}%
  \begin{tcolorbox}[enhanced,colback=gray!4,colframe=gray!55!black,
    boxrule=0.6pt,arc=1.5pt,left=4pt,right=4pt,top=2pt,bottom=2pt,
    fonttitle=\small\bfseries,title={Algorithm~\thealgo.\ #2},#1]%
  \small
  \begin{enumerate}[label=\scriptsize\arabic*,leftmargin=1.6em,itemsep=0pt,topsep=0pt]%
}{%
  \end{enumerate}%
  \end{tcolorbox}%
}
\newcommand{\cmt}[1]{\hfill{\color{gray!70!black}\textit{\footnotesize #1}}}
\newcommand{\kw}[1]{\textbf{#1}}
\newcommand{\ind}{\hspace*{1.2em}}

\newcommand{\Sec}[1]{Section~\ref{#1}}

\newcommand{\corrmark}{\textsuperscript{\normalfont$\ast$}}

\newcommand{\logorow}{%
  \raisebox{-.5\height}{\includegraphics[height=11mm]{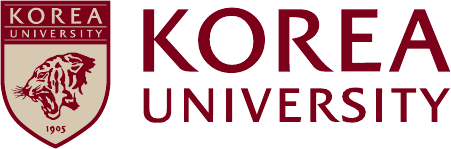}}\hspace{10mm}%
  \raisebox{-.5\height}{\includegraphics[height=11.7mm]{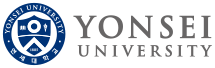}}\hspace{10mm}%
  \raisebox{-.5\height}{\includegraphics[height=4.5mm]{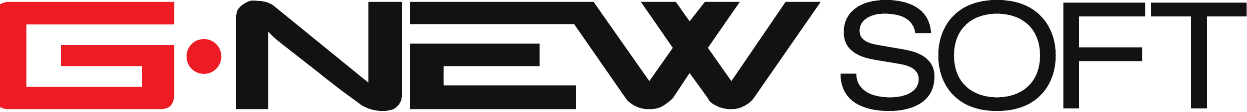}}}

\title{\vspace*{-1.5em}\logorow\\[9mm]
\textbf{A Self-Learning Logical World Model\\for Hyperspectral Image Analysis:\\System Design and Initial Results}\\[6pt]
\large Technical Report}

\author[1]{Jee~Eun~Kim}
\author[1]{Donghyeon~Choi}
\author[1]{Sunho~Lee}
\author[1]{Seonhwa~Kim}
\author[1]{Jungin~Jang}
\author[1]{Woo~Kyoung~Han}
\author[1]{Byeonghun~Lee}
\author[1]{Pureum~Kim}
\author[1]{Hyunmin~Cho}
\author[1]{Jiwon~Kim}
\author[1]{Dahoon~Park}
\author[1]{Yongjoo~Jang}
\author[1]{Donghun~Lee}
\author[1]{Yejun~Choi}
\author[1]{Yeeun~Hong}
\author[1]{Yunjae~Moon}
\author[1]{Seungmin~Lim}
\author[1]{Sangmin~Lee}
\author[1]{Duhyeon~Kim}
\author[1]{Seunghun~Lee}
\author[3]{Matthew~Bodenham}
\author[2]{Hojin~Kim}
\author[2]{Hamin~Koo}
\author[2]{Jinhyeong~Kim}
\author[2]{Beomsik~Cho}
\author[4]{Tae~Hoon~Lim}
\author[4]{Dae~Seoung~Kim}
\author[1]{Jaeha~Kung\corrmark}
\author[2]{Jaehyung~Kim\corrmark}
\author[1]{Hae~Beom~Lee\corrmark}
\author[1]{Kyong~Hwan~Jin\thanks{Corresponding authors.}}
\affil[1]{Korea University}
\affil[2]{Yonsei University}
\affil[3]{DGIST}
\affil[4]{GNewSoft Co., Ltd.}
\date{}

\begin{document}
\maketitle
\thispagestyle{empty}

\begin{abstract}
\noindent
Hyperspectral data are scarce and costly to label.
Building an end-to-end model for every new scene is therefore expensive.
This report describes the design and an initial implementation of a self-learning logical world model for hyperspectral image analysis.
The model keeps an explicit, revisable picture of the scene.
A hyperspectral vision-language model (VLM) reads each image window and writes a small scene graph.
Code converts the graph into propositions that are true, false or unknown and carry a probability.
A knowledge layer stores a land-cover ontology and first-order rules that are hand-written or mined.
It also holds a Markov logic network (MLN), a Bayesian memory for each region and a spectral knowledge bank.
For each new detection, a language model answers one closed multiple-choice question instead of rewriting the state.
Rules are checked only around changed facts.
Conflicts stay in the state as weighted cases.
Queries are designed to return a proof trace, or ``unknown'' with a window to inspect next.
A root-cause-guided agent and recursive self-improvement rounds are designed to repair rules, the ontology and the graph parser.
We tested the system on nine pre-registered streams from three public scenes.
Deciding instead of rewriting left fewer wrong regions in the state (6.1 vs.~8.8 on average).
This held in every scene in all six runs.
Deciding also needed about 4 output tokens per window instead of 752.
Rule checks kept the state consistent but did not make it correct.
About 90\% of the remaining wrong regions triggered no consistency rule.
Preliminary experiments suggest that checks against the observed spectrum find far more of these errors (60\% vs.~9\% at matched false alarms, in two of three scenes).
Consistency is therefore not correctness.
A self-learning world model needs checks grounded in evidence and actions that repair errors.
\end{abstract}

\clearpage
{\hypersetup{linkcolor=black}\tableofcontents}
\clearpage

\section{Introduction}\label{sec:intro}

An agent that analyses a scene over many observations needs a picture of the world that it can read, check and correct.
Large models usually keep this picture implicitly in their context or weights and rewrite it after each new observation.
Errors then accumulate.
A model that sees its own earlier mistakes tends to make more of them~\cite{sinha2026illusion}, and an early error in a pipeline becomes harder to detect at each later stage~\cite{singh2026snowball}.

\paragraph{Why a world model for hyperspectral data.}
Hyperspectral images record a spectrum at every pixel, so each pixel is physical evidence about materials.
Expert questions about land cover are also naturally logical, such as ``is there a corn field next to a road?''
Yet hyperspectral data are scarce.
Public scenes are few and small, sensors differ in bands and resolution, and pixel labels require field surveys or expert time.
End-to-end models therefore need new labels and retraining for almost every sensor and scene.
A human analyst adapts much faster by using structured knowledge about land-cover classes, spatial layout and spectral signatures.
We hypothesize that a world model built in the same way can match end-to-end accuracy with far less labelled data, compute and training time.
Such a model parses a scene into a graph, links the graph to an ontology, reasons with first-order and Markov logic, and consults a knowledge bank.
This report builds the components, measures each one and analyses where the errors come from. A direct test of the hypothesis is left for future work.

\paragraph{Design principles.}
Three principles guide the design.
\begin{itemize}
\item \emph{Structure saves data.} Graph parsing, an ontology, logic and a knowledge bank let the system reuse knowledge across scenes, so a new scene needs few labels. We will test this against end-to-end baselines in future work (\Sec{sec:limits}).
\item \emph{Self-improvement must reach the representation.} Errors that remain after logical checks are consistent and plausible, so rules cannot see them. A repair agent should therefore edit the ontology and the graph parser, not only rules and thresholds (\Sec{sec:res-anatomy}).
\item \emph{Knowledge must stay up to date.} A knowledge bank with retrieval (RAG) can be updated at run time from spectral libraries, land-cover vocabularies and documents. The world model can then use new knowledge without retraining the perception model (\Sec{sec:specdict}).
\end{itemize}

\paragraph{Scope.}
The target system keeps explicit rules and true/false propositions, reasons about missing information with Bayesian methods, adds propositions inductively and improves itself.
This report covers the full design.
The system perceives each window as propositions (Sections~\ref{sec:perception}--\ref{sec:parsing}) and manages beliefs with a knowledge layer and a decision-based update (Sections~\ref{sec:knowledge}--\ref{sec:update}).
It is designed to answer queries with proof traces (\Sec{sec:query}) and repairs errors through a root-cause-guided agent and self-improvement rounds (\Sec{sec:selfimprove}).
Validation on unseen scenes and sensors is left for future work (\Sec{sec:limits}).
We report measurements for the parts built so far and designs with first diagnostics for the rest.
Video and robotics are out of scope.
\Sec{sec:limits} discusses the limitations of the current system.

\paragraph{Contributions.}
\begin{enumerate}
\item A system design in eight blocks (Figure~\ref{fig:arch}). Each block has an input--output contract, a status and an algorithm.
\item A hyperspectral VLM and a graph parser that turn image windows into scene graphs and into propositions with an explicit \emph{unknown} value (Sections~\ref{sec:perception}--\ref{sec:parsing}).
\item A state update that decides instead of rewriting. A language model answers one closed multiple-choice question per detection, and rules are checked only around changed facts. On pre-registered test streams the update keeps fewer wrong facts than rewriting at a fraction of the output cost, and the gap exceeds the run-to-run variation (Sections~\ref{sec:update} and~\ref{sec:res-wm}).
\item An analysis showing that consistency is not correctness. Most remaining errors are plausible perception errors that no consistency rule detects, and they persist when the window is viewed again (\Sec{sec:res-anatomy}).
\item Preliminary evidence that checks against observations catch many more of these errors than consistency rules and that learned MLN weights tend to improve calibration (\Sec{sec:res-proxy}).
\end{enumerate}

\section{Related work}\label{sec:related}

\paragraph{Hyperspectral and remote-sensing foundation models.}
Hyperspectral foundation models are pre-trained on large hyperspectral archives~\cite{hypersigma2025,spectralearth2024,hyperfree2025,specaware2025}.
Vision-language models for spectral or aerial imagery answer questions or extract land cover from text prompts~\cite{spex2025,earthvqa2024}, and benchmarks such as VRSBench~\cite{vrsbench2024} evaluate them.
Relation-level benchmarks and scene graphs for aerial imagery also exist~\cite{recon1m2024,aug2024,tstar2026}.
These models do not keep an explicit, revisable state of propositions.
Our VLM serves as the perception front end of such a state.

\paragraph{Language models as world models.}
Language models have been used to simulate text environments~\cite{wang2024textsim}, to write world models as code~\cite{tang2024worldcoder} or as compositions of programs~\cite{poeworld2025}, and to build planning domains~\cite{guan2023llmwm}.
They have also been used to define or predict world states as graphs~\cite{gwm2025,worldgraph2026}.
Large generative world models are trained on agent trajectories~\cite{qwen2026agentworld}.
AriGraph~\cite{anokhin2025arigraph} keeps a knowledge-graph world model for text games and updates it by letting a model write outdated and new triplets.
Belief revision by language models is measured in~\cite{beliefr2024}, and belief updates can be moved to an external Bayesian module~\cite{beliefstate2026}.
QuBE builds a task belief state by answering questions~\cite{qube2024}.
This is close to our closed questions, but QuBE has no logic checks or cases.
Apart from the external Bayesian module~\cite{beliefstate2026}, the model in these works generates the new state or the edit.
Closer to us, a decision model returns a distribution over fixed options instead of text~\cite{sifa2026jevtrust}.
Such a model has been compared with general models for updating a small text-game state~\cite{song2026wmdecision}.
Decision models lose accuracy when several updates of one entity pile up~\cite{wang2026jevlimits}, and their probabilities need calibration before use as weights~\cite{sifa2026jevtrust}.
Decision-aware and agent-editing world models judge actions and revise contaminated state, but their state is a set of typed fields or a natural-language record~\cite{shen2026wdm,sun2026agentediting}.
We use the decision-model idea with a logical state.

\paragraph{Error accumulation.}
Long multi-step generation fails with growing probability~\cite{dziri2023faith}, and models cannot reliably correct their own reasoning without external feedback~\cite{huang2024selfcorrect}.
Long-horizon execution degrades as a model conditions on its own errors~\cite{sinha2026illusion}.
In a multi-stage pipeline, hallucinations move through states that are increasingly hard to detect, and checks at stage boundaries catch more than a check at the end~\cite{singh2026snowball}.
We found no work that measures when checks stop errors from accumulating in a logical world state.
\Sec{sec:res-anatomy} reports such a measurement for our system.

\paragraph{Scene graphs as world state.}
Robotics uses 3D scene graphs as maps~\cite{hughes2022hydra,gu2023conceptgraphs} and plans over them~\cite{rana2023sayplan,momallm2024}.
These graphs are updated during exploration or when the scene changes~\cite{momallm2024,yan2024dovsg} and aligned with domain predicates for planning~\cite{dcsg2025}.
DovSG updates only the part of the graph around changed objects~\cite{yan2024dovsg}.
Our local check has the same shape but uses logic rules and an explicit \emph{unknown}.

\paragraph{Neuro-symbolic reasoning and probabilistic logic.}
Language models can translate problems into first-order logic for a solver~\cite{pan2023logiclm,olausson2023linc}.
Probabilistic logic programming~\cite{manhaeve2018deepproblog,li2023scallop}, differentiable logic gate networks~\cite{petersen2022difflogic} and semantic losses~\cite{xu2018semanticloss,lococo2024} combine learning with logic.
LASER uses temporal-logic specifications as a training signal for video scene graphs~\cite{huang2025laser}.
Language models can also write rule sets as answer-set programs checked by a solver~\cite{declkd2024,aspdistill2026} or revise natural-language rules from interaction~\cite{automanual2024}.
Markov logic networks~\cite{richardson2006mln} and probabilistic soft logic~\cite{bach2017hlmrf} attach weights to first-order rules.
We use MLN as the formalism of the knowledge layer (\Sec{sec:mln}).

\paragraph{Ontologies, knowledge graphs and retrieval.}
KnowWhereGraph is a geospatial knowledge graph~\cite{knowwheregraph2024}.
Language models have been used to evaluate ontologies~\cite{oeassist2025}, to link entities~\cite{lela2026} and to fill knowledge bases from text~\cite{caufield2024spires}.
Graph-based retrieval builds knowledge graphs from documents~\cite{edge2024graphrag,lightrag2025,hipporag2024}.
A remote-sensing retrieval-augmented generation model with a world-knowledge dataset is proposed in~\cite{rsrag2025}.

\paragraph{Self-improvement, root-cause analysis and continual learning.}
Program search with language models~\cite{funsearch2024}, self-referential and self-modifying agents~\cite{dgm2025,godelagent2025,stop2024} and reflective prompt evolution~\cite{gepa2026} improve systems by proposing and testing edits.
RCAgent applies autonomous agents to root-cause analysis in cloud systems~\cite{rcagent2024}.
The design of our agent is inspired by RoHa-SGG~\cite{kim2026rohasgg}, which uses root-cause analysis to guide harness search for scene-graph generation.
Rewards without labels can come from self-certainty or majority votes~\cite{intuitor2026,ttrl2025}.
Even random rewards can raise scores for some models~\cite{spuriousrewards2025}, so such gains need a control.
Continual learning guards against forgetting with episodic memory~\cite{gem2017} or orthogonal adapters~\cite{olora2023}, and task models can be merged afterwards~\cite{ties2023}.
Continual-learning benchmarks and surveys for multimodal models include~\cite{coin2024,mllmclsurvey2025}.

\paragraph{Meta-learning.}
MAML~\cite{finn2017maml} and Reptile~\cite{nichol2018reptile} learn initialisations for fast adaptation, and Meta-Adapter meta-learns an online few-shot adapter for CLIP~\cite{metaadapter2023}.

\section{System overview}\label{sec:overview}

\begin{figure}[t]\centering
\includegraphics[width=\textwidth]{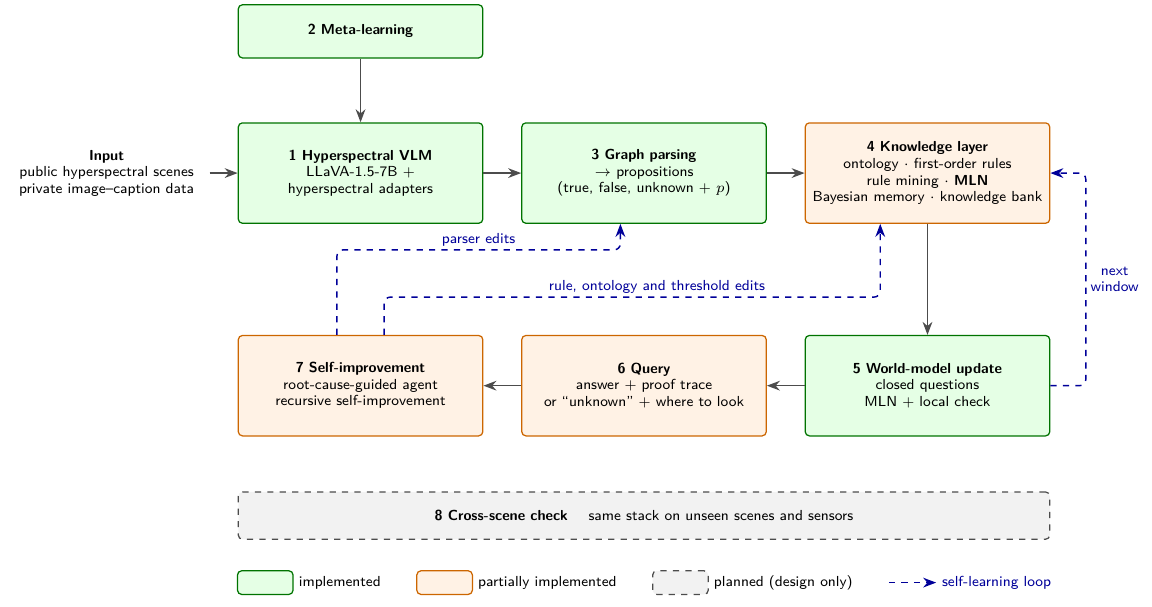}
\caption{Overview of the current system (blocks 1--8). Solid arrows show one pass from an image window to an answer. Dashed arrows show the self-learning loop, which repairs rules, the ontology and graph parsing, and the arrival of the next window. Fill colour shows whether a block is implemented, partially implemented or planned.}\label{fig:arch}
\end{figure}

The system keeps its picture of a scene as a set of logical graphs and revises it whenever a new window arrives (Figure~\ref{fig:arch}).
In the current system the scene is static and is observed through small overlapping windows, one after another.
The state therefore changes only when a window adds information or when perception was wrong.
The system does not model change over time.

\paragraph{Blocks.}
Table~\ref{tab:blocks} lists the eight blocks, their status and the sections that describe them.
A block is implemented, partially implemented or planned. Partially implemented blocks have parts that so far exist only in preliminary experiments or as designs, and the text marks such results as preliminary.

\begin{table}[t]\centering\small
\caption{Blocks of the current system and their status.}\label{tab:blocks}
\begin{tabularx}{\textwidth}{@{}l X l l l@{}}
\toprule
Block & What it does & Status & Section & Algorithm\\
\midrule
1 Hyperspectral VLM & reads an image window (LLaVA-1.5-7B with hyperspectral adapters) & \tcore & \ref{sec:perception} & --\\
2 Meta-learning & learns a starting point for new scenes (Reptile) & \tsmall & \ref{sec:meta} & \ref{alg:meta}\\
3a Graph parsing & the VLM writes a small JSON graph and code completes it & \tcore & \ref{sec:parsing} & \ref{alg:parse}\\
3b Propositions & true, false or unknown statements with a probability & \tcore & \ref{sec:props} & --\\
4a Ontology & links class names to parent types and external vocabularies & \tsmall & \ref{sec:onto} & --\\
4b First-order rules & hand-written and mined rules, local check and evidence rules & \tcore & \ref{sec:fol} & \ref{alg:evid}\\
4c Rule mining & proposes candidate rules from public label maps & \tsmall & \ref{sec:mining} & --\\
4d MLN & weighted cases with fixed weights (weight learning in preliminary experiments) & \tsmall & \ref{sec:mln} & \ref{alg:mln}\\
4e Bayesian memory & belief per region and detection of missing variables & \tsmall & \ref{sec:memory} & --\\
4f Knowledge bank & spectral dictionary of the scene (an updatable external store is planned) & \tsmall & \ref{sec:specdict} & --\\
5 Update & decision model with closed questions, MLN and local check & \tcore & \ref{sec:update} & \ref{alg:decide}\\
6 Query & answers queries (proof traces in preliminary experiments, choosing the next window planned) & \tsmall & \ref{sec:query} & --\\
7 Self-improvement & root-cause-guided agent (preliminary experiments) and recursive self-improvement rounds (designed) & \tsmall & \ref{sec:selfimprove} & \ref{alg:rca}, \ref{alg:rsi}\\
8 Cross-scene check & runs the same system on unseen scenes and sensors & \troad & \ref{sec:limits} & --\\
\bottomrule
\end{tabularx}
\end{table}

\paragraph{Self-learning loop.}
Errors found by MLN inference over the rules and the knowledge bank go to the root-cause-guided agent.
The agent proposes edits to rules, the ontology or graph parsing.
Each edit is validated by rule mining, regression tests and refitted MLN weights.
The agent can therefore question an ontology link or a parsing step, not only a rule.
In the current system the path from the VLM to MLN inference runs and is measured, while the agent has been tested in preliminary experiments or is designed only.

\subsection{Data}\label{sec:data}
\textbf{Public scenes.} We use nine public hyperspectral scenes with pixel labels.
They are Indian Pines~\cite{baumgardner2015indianpines}, Salinas, Pavia University and Pavia Centre~\cite{ehu_scenes}, Kennedy Space Center and Botswana~\cite{ham2005rf}, Chikusei, and Dioni and Loukia from HyRANK~\cite{karantzalos2018hyrank}.
The world-model experiments use Indian Pines, Salinas and Pavia University, the only scenes for which we have computed reference graphs from the label maps (\Sec{sec:schema}).
Meta-learning uses Salinas, Kennedy Space Center, Botswana, Dioni, Loukia and Chikusei for meta-training, Botswana and Chikusei for validation, and Indian Pines and Pavia University for testing.

\textbf{Private image--caption data.} We also use a private dataset of about 20,000 hyperspectral image tiles paired with natural-language descriptions.
The dataset is not publicly available due to data-use restrictions.

\section{Hyperspectral VLM for perception}\label{sec:perception}

Block~1 turns a hyperspectral window into visual information that the parser (block~3) writes as a graph.
Its detection precision and recall on regions (\Sec{sec:props}) set the evidence weights used in the knowledge layer and the update.

\paragraph{Backbone and adapters.}
We use LLaVA-1.5-7B~\cite{liu2023llava,liu2024llava15} as the backbone. It combines Vicuna-7B~\cite{chiang2023vicuna} with a CLIP ViT-L/14-336 encoder~\cite{radford2021clip}.
We reproduced it with our own training (Table~\ref{tab:perception}).
Hyperspectral input enters through one of four adapters.
They reduce the bands to three channels with principal component analysis (PCA), select three representative bands, learn a $1{\times}1$ convolution from 10 to 3 channels, or widen the patch embedding to 10 channels.
Fine-tuning uses LoRA~\cite{hu2022lora} or trains the projector only.
The parser (\Sec{sec:parsing}) uses the PCA adapter. The 10-channel adapters gave no accuracy gain in our tests.
Three PCA channels discard most of the spectrum, so a full-band spectral encoder is the main open item for perception.

\begin{table}[t]\centering\small
\caption{Perception results, measured outside the world-model pipeline. Accuracy is the mean $\pm$ s.d.\ over 5 random splits with projector-only training and PCA input. Speed is measured with batch size 1 and counts generation time only.}\label{tab:perception}
\begin{tabularx}{\textwidth}{@{}>{\raggedright\arraybackslash}p{3.3cm} >{\raggedright\arraybackslash}X >{\raggedright\arraybackslash}p{3.9cm}@{}}
\toprule
Experiment & Condition & Result\\
\midrule
VLM reproduction & ours vs public LLaVA-1.5-7B on ScienceQA-IMG~\cite{lu2022scienceqa} / TextVQA~\cite{singh2019textvqa} / POPE F1~\cite{li2023pope} & 66.83 / 57.67 / 86.28 vs 69.51 / 58.21 / 85.88\\
Pixel question answering, standard split & Indian Pines / Salinas / Pavia University. Test pixels have training pixels as neighbours. & 92.7$\pm$0.9 / 90.6$\pm$1.4 / 90.1$\pm$1.7\\
Pixel question answering, spatially separated split & same scenes. Test regions are apart from training regions. & 24.1$\pm$21.5 / 55.9$\pm$6.1 / 51.9$\pm$7.5\\
Speed & VLM alone, 16 answer tokens, one RTX PRO 6000 GPU & 3.64 items/s\\
Image--caption retrieval (private data) & $1{\times}1$ convolution input. R@5 among 2,401 candidates, image$\to$caption / caption$\to$image (chance 0.2\%) & 10.6\% / 11.7\%\\
\quad among 100 candidates & 99 random negatives (chance 5\%). In brackets, the 99 spectrally closest negatives. & 67.3\% / 68.2\% \ (24.5\% / 25.3\%)\\
\bottomrule
\end{tabularx}
\end{table}

\paragraph{Results.}
Table~\ref{tab:perception} summarises perception.
Accuracy reaches about 90\% on the standard split. It is lower (24--56\%) when test regions are spatially separated from training regions, which is the harder setting and the target for the full-band encoder.
The speed of 3.64 items/s is for the VLM alone.
It is not the speed of the full system, which also writes a graph and answers decision questions (writing a graph takes about 18--26\,s per window in our parser comparison).
Retrieval depends strongly on the candidate set.
Among 100 candidates with random negatives, the correct caption is in the top five for about two thirds of the images.
With the 99 spectrally closest tiles as negatives, this drops to about a quarter.

\subsection{Meta-learning for new scenes}\label{sec:meta}
Meta-learning aims to learn a starting point that adapts to a new scene, with another sensor or other classes, from a few labelled pixels.
We meta-train only the projector, which connects the vision encoder to the language model, with Reptile~\cite{nichol2018reptile} (Algorithm~\ref{alg:meta}).
First-order MAML~\cite{finn2017maml} is an alternative.
The key control is \emph{mixed pre-training}, which uses the same scenes and the same number of examples without the meta-objective.
Settings are selected on validation scenes (Botswana and Chikusei), and Indian Pines and Pavia University are used only for the final test.
The starting model was never trained on these public scenes.

\begin{algobox}{Meta-learning a starting point (Reptile).}\label{alg:meta}
\item Each task $\tau$ has a scene from \{Salinas, Kennedy Space Center, Botswana, Dioni, Loukia, Chikusei\}, a random class subset and $K\in\{1,5,20\}$ labelled pixels per class
\item Train only the projector $\theta$ (AdamW~\cite{loshchilov2019adamw})
\item \kw{repeat}: sample a task $\tau$ and set $\theta' \leftarrow \theta$ after a few inner steps on its support set
\item \ind $\theta \leftarrow \theta + \epsilon\,(\theta'-\theta)$, with $\epsilon$ annealed from 1 to 0 \cmt{alternative: first-order MAML}
\item Select the setting and the number of adaptation steps $S$ on the validation scenes \cmt{$S{=}80$}
\item Test by adapting to Indian Pines and Pavia University with $K$ pixels per class for $S$ steps
\item Primary comparison, fixed in advance: meta-learning minus mixed pre-training at $K{=}5$
\end{algobox}

\begin{table}[t]\centering\small
\caption{Meta-learning results, measured outside the world-model pipeline. Average accuracy (AA, \%) after adaptation with $K{=}5$ labelled pixels per class and $S{=}80$ steps. Differences are means over the two test scenes with 95\% bootstrap confidence intervals.}\label{tab:meta}
\begin{tabular}{@{}lccc@{}}
\toprule
 & Start & Mixed pre-training & Meta (Reptile)\\
\midrule
Validation (Botswana, Chikusei), 20 / 80 steps & 40.0 / 75.2 & 56.0 / 73.3 & 57.2 / 73.1\\
Test Indian Pines & 65.4 & 71.2 & 70.1\\
Test Pavia University & 64.2 & 66.9 & 64.2\\
\midrule
Mixed $-$ start, AA & \multicolumn{3}{c}{$+4.23$ [$+1.14$, $+7.64$]; at 20 steps $+9.38$ [$+6.21$, $+12.62$]}\\
Meta $-$ start, AA & \multicolumn{3}{c}{$+2.38$ [$-0.70$, $+5.80$]}\\
Meta $-$ mixed, AA (primary) & \multicolumn{3}{c}{$-1.85$ [$-3.86$, $+0.21$]}\\
\quad per test scene & \multicolumn{3}{c}{Indian Pines $-1.1$, Pavia University $-2.6$}\\
\bottomrule
\end{tabular}
\end{table}

\paragraph{Results.}
Pre-training on the six other scenes makes adaptation to an unseen scene faster and better.
Mixed pre-training improves on the starting model by 4.2 points of average accuracy (AA) after 80 steps and by 9.4 points after 20 steps (Table~\ref{tab:meta}).
The meta-objective gave no further gain in this setting.
Meta-learning minus mixed pre-training is $-1.85$ AA [$-3.86$, $+0.21$], and $-0.81$ [$-3.40$, $+1.61$] with clustered support pixels.
This suggests that what transfers across scenes is mainly how to read hyperspectral input.
Knowledge about classes and their relations must come from elsewhere, which is the role of the ontology and the knowledge bank.

\section{Graph parsing and the proposition layer}\label{sec:parsing}
This section describes how a window becomes a scene graph and then a set of propositions.

\subsection{Graph format}\label{sec:schema}
Each window yields a scene graph in two steps.
The VLM writes a compact JSON object, and code completes it.
The VLM output lists entities, attributes, variables and relations.
An entity is a connected land-cover region with a class, a coarse position and a bounding box.
Variables hold continuous values, such as the area fraction or the vegetation index of a region.
Relations use five predicates (\emph{adjacent}, \emph{contains}, \emph{left of}, \emph{above} and \emph{larger than}).
A graph contains at most 10 entities.
Code then assigns identifiers, maps class names to a fixed vocabulary, removes invalid references and converts boxes to scene coordinates.
It also adds ground propositions such as \texttt{adjacent(r1,r4)} or \texttt{ge(area\_frac(r3),0.05)}.
Continuous values become propositions through per-variable thresholds, which can be changed without retraining.
The defaults are simple, for example 5\% of the window area or a normalized difference vegetation index (NDVI) of 0.2, and domain experts can refine them.

\paragraph{Reference graphs.}
We compute reference graphs from the label maps of the public scenes.
A region is an 8-connected component of one class with at least 10 pixels.
Two regions are adjacent if they are at most 3 pixels apart.
\emph{Left of} and \emph{above} compare region centres with a margin of 2\% of the window, and \emph{larger than} requires an area ratio of at least 1.2.
The reference graphs cover labelled land cover only.
Converting a reference graph to the training format and back gives F1 1.000, so the format itself does not limit the scores.

\begin{algobox}{Hyperspectral window $\rightarrow$ scene graph (parsing).}\label{alg:parse}
\item \kw{Input:} cube $X\in\mathbb{R}^{H\times W\times B}$, window $w=(x,y,32,32)$, output schema $\mathcal{S}$, scene vocabulary $V$
\item $X_w \leftarrow \mathrm{crop}(X,w)$; \ $Z \leftarrow \mathrm{PCA}_3(X_w)$ \cmt{PCA fitted per scene on its training region}
\item $I \leftarrow \mathrm{upscale}(Z,336)$; \ prompt $\leftarrow$ template$(V,\mathcal{S})$
\item $J \leftarrow \mathrm{VLM.generate}(I,\text{prompt},T{=}0)$ \cmt{schema-constrained decoding planned}
\item \kw{if not} valid$(J,\mathcal{S})$ \kw{then} $J\leftarrow\emptyset$ (parse failure)
\item $G \leftarrow$ canonicalize$(J)$: temporary names $\rightarrow$ ids, class names $\rightarrow V$, boxes $0$--$1000\rightarrow$ scene pixels
\item \kw{for} region $r\in G$: variables$(r)\leftarrow$ spectral statistics of $X_w$ inside box$(r)$ \cmt{reference graphs only}
\item match candidates to state regions by the same class and an overlap of at least 0.5 of the smaller box (used by Algorithm~\ref{alg:decide})
\item \tagdesign{} merge regions cut by the window edge, split regions whose box keeps growing, and keep masks as well as boxes
\item \kw{return} $G$ (entities, variables, relations, confidences)
\end{algobox}

\subsection{Training the parser}\label{sec:parser}
We train the parser on Indian Pines, Salinas and Pavia University.
We keep 10 representative bands, cut $32{\times}32$ windows and drop windows with less than 30\% labelled pixels.
A contiguous band of rows or columns, about 30\% of each scene, is held out for testing with a 16-pixel guard strip on each side.
The band was chosen from label counts only.
This gives 44 test windows, 16 of which have reference relations.
We train LoRA adapters (rank 64) on the language model of LLaVA-1.5-7B and keep the image encoder and projector frozen.
Training uses a learning rate of $2{\times}10^{-4}$ with cosine decay, a batch size of 8 and a loss on answer tokens only.

We compare five training settings (Table~\ref{tab:parser}).
P1 uses 621 windows with a compact target.
P2 adds attributes, variables and up to 42 relations.
P3 uses 4,680 examples from overlapping windows (stride 4) in six orientations.
P4 uses all 13,431 examples for one epoch, and P5 trains on the same data for two epochs.

\begin{table}[t]\centering\small
\caption{Parser results on the 44 test windows. Relation F1 uses the 16 windows with reference relations. Untrained models receive the same windows and prompt. Bold marks the best value in each column.}\label{tab:parser}
\begin{tabular}{@{}lccccc@{}}
\toprule
Model & Node F1 & Relation F1 & Proposition F1 & \shortstack{Area\\accuracy} & \shortstack{Rule violations\\per window}\\
\midrule
LLaVA-1.5-7B, untrained & 0.043 & 0.000 & 0.019 & 0.000 & 0.00\\
Qwen3-VL-8B~\cite{qwen3vl}, untrained & 0.081 & 0.018 & 0.057 & 0.000 & 0.07\\
Qwen4-35B-A3B~\cite{qwen4_35b_a3b}, untrained & 0.215 & 0.006 & 0.161 & 0.091 & 0.00\\
P1 & 0.314 & 0.042 & 0.204 & 0.053 & 0.05\\
P2 & 0.325 & 0.071 & 0.360 & 0.068 & 0.11\\
P3 & 0.448 & 0.044 & 0.477 & 0.121 & 0.16\\
P4 & \textbf{0.623} & 0.328 & \textbf{0.631} & 0.167 & 0.27\\
P5 & 0.594 & \textbf{0.392} & 0.608 & \textbf{0.210} & 0.11\\
\bottomrule
\end{tabular}
\end{table}

\paragraph{Results.}
Task-specific training is essential.
Untrained models, including the larger Qwen4-35B-A3B, reach a node F1 of at most 0.215 on false-colour PCA input.
More training windows from the same scenes give the largest gain.
From P2 to P4, node F1 rises from 0.325 to 0.623 and relation F1 from 0.071 to 0.328 (Table~\ref{tab:parser}).
A second epoch changes little (mean change over the three F1 scores $+0.004$, 95\% bootstrap interval [$-0.045$, $+0.055$]).
All predicates improve together, which suggests that most relation errors come from a missing or misclassified region rather than from the relation itself.

Node F1 matches regions loosely, by class and coarse location.
The world model uses a stricter matching that requires the same class and a box intersection over union (IoU) of at least 0.5.
Under this matching, P4 reaches a detection precision of 0.42 and a recall of 0.40 on 67 development windows.
With perfect observations, the update with rules only reaches a state F1 of 0.97 on the development streams (0.94--1.00 across scenes).
Perception is therefore the main bottleneck, and better perception should translate directly into a better state.

\subsection{Three-valued propositions with probabilities}\label{sec:props}
Code unfolds the graph into class, presence, attribute, relation and numeric propositions, for example \texttt{class(e,c)} and \texttt{present(c)}.
A numeric proposition gets a probability from the value $v$ and spread $\sigma$ of its variable as $p=1-\Phi((\theta-v)/\sigma)$.
\emph{Unknown} is kept separate from \emph{false} because large parts of each scene are unlabelled.
A class missing from the label map may still occur in an unlabelled area, and an unmentioned relation is not a negated one (open-world assumption).
For one public tile, the format yields 95 propositions that all pass the format check.
Inside the labelled area seen so far, the reference graph and the query engine treat a class with no labelled region as absent (closed world).
Outside this area, and for relations, the state stays open-world.

\paragraph{Observation reliability.}
On the 67 development windows, P4 detects an existing region with rate $r=0.395$ at a precision of 0.42.
The approximate false-detection rate per window and class is $f=0.087$, which gives an approximate log-likelihood ratio of $\log(r/f)=1.51$.
These rates set the evidence weights in the memory and the MLN (\Sec{sec:knowledge}).

\paragraph{Calibration.}
The parser does not yet output calibrated confidences.
Token log-probabilities of the class slot or agreement over repeated reads could provide them, calibrated on development windows with temperature scaling~\cite{guo2017calibration}.

\section{Knowledge layer}\label{sec:knowledge}
Block~4 holds what the system knows beyond a single window.
It contains an ontology, first-order rules that are hand-written or mined, a Markov logic network (MLN)~\cite{richardson2006mln}, a per-region memory and a knowledge bank.
The MLN weights turn rules and observations into probabilities, and the knowledge bank supplies evidence that the rules can check.

\subsection{Hyperspectral ontology}\label{sec:onto}
The ontology links the class names of the nine public scenes, such as Corn-notill, Asphalt and Scrub, to four parent types (crop, vegetation, bare ground and built) and to materials.
It also maps query words such as ``road'' or ``corn'' to classes.
Future work could link it to a standard land-cover scheme and to material names in spectral libraries, and add synonyms and partial links for mixed classes such as Buildings-Grass-Trees-Drives.

Class confusions concentrate within parent types.
Of the wrong-class regions, 61--75\% share the parent type of the true class, compared with 0.33--0.54 expected by chance (\Sec{sec:res-anatomy}).
The self-improvement agent (\Sec{sec:rca}) is therefore designed to treat the ontology as editable.
When errors concentrate on one concept, it may propose to split or merge the concept, relink a mixed class or add a synonym.
Each such edit passes the same gate as a mined rule.

\subsection{First-order rules and local checks}\label{sec:fol}
The consistency rules in Table~\ref{tab:rules} run in a forward-chaining engine.
After each window, the update checks rules only around the regions it changed and their neighbours (Algorithm~\ref{alg:evid}), instead of checking all region pairs.

\begin{table}[t]\centering\small
\caption{Consistency rules used in the experiments. The last column gives the action taken when a rule is violated.}\label{tab:rules}
\begin{tabularx}{\textwidth}{@{}l X l@{}}
\toprule
Rule & Logic & Action\\
\midrule
Same region & $\mathit{class}(X,C)\wedge \mathit{class}(Y,C)\wedge \mathit{overlap}(X,Y)\geq 0.5 \rightarrow X{=}Y$ & merge\\
Exclusive classes & $\mathit{class}(X,C)\wedge \mathit{class}(Y,D)\wedge C\neq D \rightarrow \neg \mathit{same\_place}(X,Y)$ & split into cases\\
Adjacency symmetric / irreflexive & $\mathit{adj}(X,Y)\rightarrow \mathit{adj}(Y,X)$; \ $\neg \mathit{adj}(X,X)$ & enforced by the data structure\\
Adjacency needs contact & $\mathit{adj}(X,Y)\rightarrow \mathit{gap}(X,Y)\leq 3$ px (+2 px for rounding) & remove relation\\
Presence & $\mathit{class}(X,C)\rightarrow \mathit{present}(C)$ & derived\\
Class hierarchy & $\mathit{class}(X,C)\wedge \mathit{is\_a}(C,S)\rightarrow \mathit{class}(X,S)$ & derived\\
Minimum size & $\mathit{region}(X)\rightarrow \mathit{area}(X)\geq 10$ px & remove region\\
\bottomrule
\end{tabularx}
\end{table}

Consistency rules compare facts with each other.
Evidence rules compare facts with observations.
For example, an evidence rule can require that a spectral index of a region falls within the typical range of its class, or that the region's spectrum agrees with its class in the spectral dictionary (\Sec{sec:specdict}).
Finding an error and fixing it are separate steps, so Algorithm~\ref{alg:evid} scores each repair by the errors it removes and the new errors it creates.

\begin{algobox}{Local rule check, evidence check and repair.}\label{alg:evid}
\item \kw{Input:} state $S$, edited regions $\Delta$, rules $F$ (hand + mined + evidence), radius NEAR $=8$ px
\item $N \leftarrow \Delta \cup \{$regions within NEAR of $\Delta\}$; ground each $f\in F$ over $N$ only
\item \kw{for} each violated hard consistency rule: apply its effect (merge, split into cases, remove)
\item \tagdesign{} \kw{for} each region $x\in N$: evidence score $e(x)=P_{\text{evid}}(\mathit{class}(x)\mid \text{spectrum of }x)$ \cmt{dictionary or classifier}
\item \ind \kw{if} $e(x)<\tau$ \kw{then} flag $x$ \cmt{$\tau$ set for a fixed false-alarm rate on development streams}
\item \tagdesign{} \kw{for} each flagged $x$: choose a repair $a\in\{$keep, relabel to the evidence top-1 class, shrink the box to the evidence mask, split, delete, request another view$\}$ \cmt{closed question, Alg.~\ref{alg:decide}}
\item \ind after relabelling, match the next detections to $x$ so that the fix does not create new regions
\item \tagproxy{} record a proof trace (rule, bindings, propositions, $p$) for every derived or repaired proposition
\item soft conflicts $\rightarrow$ MLN (Algorithm~\ref{alg:mln})
\end{algobox}

\paragraph{Results.}
The local check examines 60 region pairs per window instead of 322 for a full check, with a similar state F1 ($-0.020$, \Sec{sec:res-wm}).
Evidence checks and repair actions were tested in preliminary experiments (\Sec{sec:res-proxy}).

\subsection{Rule mining}\label{sec:mining}
Rules are also mined from the reference graphs of the public scenes.
Candidates cover co-occurrence, adjacency ($\mathit{adj}(X,Y)\wedge \mathit{class}(X,c)\rightarrow \mathit{class}(Y,d)$), size and spectral ranges, and parent-level variants through the ontology.
Candidates are kept by support, confidence and lift on the training part.
A candidate is accepted only if a gate defined in advance passes on a held-out band of the same scenes.
The gate requires fewer wrong regions and no lower state F1 in $k$ of 3 scenes, limits the number of accepted rules and includes a random-rule control.
Rules tied to specific classes are used as priors within a scene.
Multi-literal rules could be refined with inductive logic programming, similar to AMIE~\cite{galarraga2013amie} or Popper~\cite{cropper2021popper}.

\subsection{Markov logic network}\label{sec:mln}
Each formula carries a weight, VLM observations enter as soft evidence, and conflicts are kept as a few weighted cases (Algorithm~\ref{alg:mln}).
The system test uses a fixed-weight form.
Each window that confirms a region adds $\log(r/f)=1.51$ to its weight, and each window that should show the region but does not subtracts $\log((1-f)/(1-r))=0.41$.
A case is scored by the sum of its region weights, and at most four cases are kept.

\begin{algobox}{Markov logic: weight learning and incremental inference.}\label{alg:mln}
\item Formulas $F$ = hand rules $\cup$ mined rules, with weights $w$
\item \tagproxy{} \kw{Learn (offline):} $\max_w \sum_a \log P(x_a\mid \mathrm{MB}(x_a);w)-\lambda\lVert w\rVert^2$ \cmt{pseudo-likelihood, weights shared across classes}
\item Rules already given to the decision model are not applied again, and each observation enters once
\item \kw{Infer (each window):} $A_\Delta \leftarrow$ ground propositions of $\Delta$ and their Markov blanket (radius 1)
\item \ind add soft evidence as unit clauses with weight $\log\frac{p}{1-p}$ \cmt{$p$ must be calibrated}
\item \ind propositions outside $A_\Delta$ keep their current maximum a posteriori (MAP) values
\item \ind \tagdesign{} Gibbs sampling on the ground network of $A_\Delta$ $\rightarrow$ marginals $P(a)$ \cmt{exact enumeration if $\leq$14 variables}
\item \ind \tagdesign{} top-$k$ MAP cases ($k\leq4$) by weighted MaxSAT or beam search $\rightarrow$ weighted cases
\item \ind \tagdesign{} \kw{if} entropy $H(a)>h^\ast$ \kw{then} flag that another window is needed
\item write marginals and cases to the state
\end{algobox}

\paragraph{Results.}
In a preliminary experiment (\Sec{sec:res-proxy}), learned MLN weights improved calibration in two of three scenes, reducing the pooled expected calibration error (ECE) from 0.655 to 0.198.
State accuracy did not change, because accuracy is limited by candidate generation.
Only 38.5\% of reference regions have any candidate with IoU $\geq0.5$, and 97\% of those are already ranked first.
Learned weights should therefore be combined with evidence checks that propose new candidates.
Each table states which MLN variant a result uses.

\subsection{Per-region Bayesian memory}\label{sec:memory}
Each region keeps an existence log-odds $\ell_r$, a Dirichlet distribution over classes with a scene prior, and Normal--Gamma posteriors for continuous variables.
After each window, $\ell_r$ is updated with the reliability rates of \Sec{sec:props} and the variables with the observed values.
The class posterior needs a calibrated confusion matrix $P(\hat c\mid c)$, which future work could estimate.
Static scenes use no decay.
If the state keeps failing to explain observations, the memory could propose a new variable, such as a spectral index or a texture feature. This step is planned.
Wrong regions persist across repeated views about 90\% of the time (\Sec{sec:res-anatomy}).
In a preliminary experiment, the memory improved on majority voting at the pixel level but not at the region level.

\subsection{Spectral knowledge bank and retrieval}\label{sec:specdict}
The knowledge bank holds what the system can look up rather than learn.
In the system test it contains a scene spectral dictionary with the class mean spectra of the training regions.
A region's mean spectrum is compared with these spectra by spectral angle and turned into soft evidence $p=\mathrm{softmax}(-\mathrm{SA}/T)$ for the MLN and a short description for the answer.
This dictionary is a nearest-class-mean model within the scene.

The bank is designed to become an updatable retrieval store (RAG)~\cite{lewis2020rag}.
New entries could come from spectral libraries such as USGS~\cite{kokaly2017usgs} and ECOSTRESS~\cite{meerdink2019ecostress}, land-cover vocabularies and documents.
Each entry would carry its source, pass the same gate as a mined rule before use, and be recorded in the answers that use it.
Retrieval could combine spectral similarity with text-embedding search over entries linked to ontology concepts.

\section{Decision-based world-model update}\label{sec:update}

\begin{figure}[t]\centering
\includegraphics[width=\textwidth]{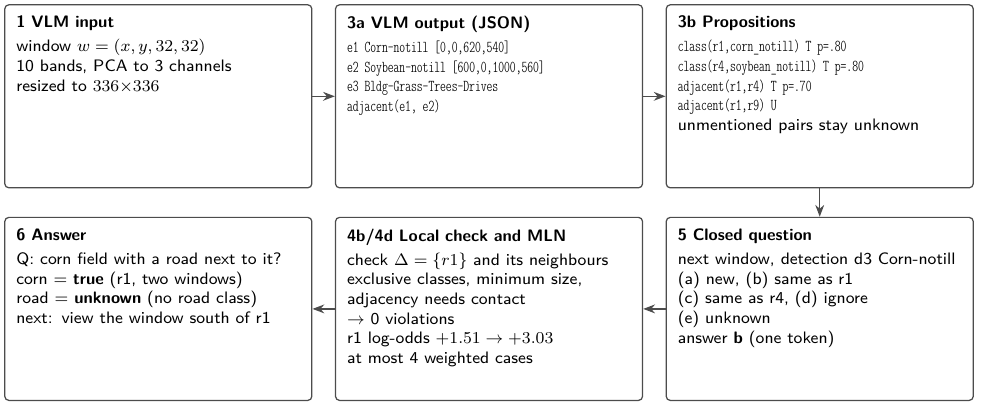}
\caption{Example of one window passing through the system. Values are illustrative and use a public Indian Pines window. T and U mark true and unknown propositions, and $p$ is their probability. The update asks one closed question per detection, and the local check covers only the changed region and its neighbours.}\label{fig:flow}
\end{figure}

A common way to update the state is to let a language model rewrite the complete graph after each window.
We instead ask closed questions, similar to the Jev decision model~\cite{song2026wmdecision}, which returns a distribution over fixed options rather than text.
For each detection a language model answers one closed multiple-choice question (new, one of up to three known regions, ignore or unknown), and code applies the choices (Algorithm~\ref{alg:decide}).
In our experiments the decision model is Qwen4-35B-A3B~\cite{qwen4_35b_a3b} in 8-bit floating point (FP8), with reasoning disabled and temperature 0.
Figure~\ref{fig:flow} follows one window through the system.

\begin{algobox}{Decision-model update with closed questions.}\label{alg:decide}
\item \kw{Input:} state $S_t$ (regions, $\leq4$ weighted cases), new graph $G_w$, language model $M$
\item \kw{for} detection $d\in G_w$:
\item \ind options $C_d \leftarrow \{$new$\}\cup\{$up to 3 known regions (same class first, then overlap)$\}\cup\{$ignore, unknown$\}$
\item \ind $(a_d,\log p_d)\leftarrow M.\mathrm{answer}(\mathrm{question}(d,C_d,\mathrm{summary}(S_t)))$ \cmt{summary covers regions near $w$, one letter is one token}
\item \kw{for} region $r$ expected visible in $w$ but unmatched: ask $\{$keep, delete, unknown$\}$ the same way
\item \tagdesign{} \kw{for} region flagged by an evidence check: ask $\{$keep, relabel, shrink box, split, delete, unknown$\}$
\item $S'\leftarrow\mathrm{apply}(S_t,\{a_d\})$; \ $\Delta\leftarrow$ regions touched
\item \tagdesign{} soft evidence $e\leftarrow\mathrm{calibrate}(\mathrm{softmax}(\log p))$
\item local check on $\Delta$ (Algorithm~\ref{alg:evid}) and MLN inference on $(S',\Delta,e)$ (Algorithm~\ref{alg:mln}) $\rightarrow S_{t+1}$
\end{algobox}

\paragraph{Why decide.}
A closed answer cannot invent a region that no detection supports, and it cannot drop regions that were not asked about.
The answer is one token long, so its output cost does not grow with the state.
It also yields a distribution over options that can become a weight in the MLN after calibration.
The trade-off is a longer input, because the prompt carries a summary of the nearby state (about 4,000 input tokens per window against 1,200 for rewriting, \Sec{sec:res-wm}).

\paragraph{Local check and cases.}
After the decisions, rules are checked only on the changed regions and their neighbours.
If two facts cannot both hold, the state splits into at most four weighted cases, scored with the fixed-weight MLN of \Sec{sec:mln}.
Queries are answered over the cases.

\paragraph{Variants compared in \Sec{sec:res-wm}.}
We compare six variants.
\emph{Rewrite} writes the whole graph as JSON after every window, and \emph{Decide} answers the closed questions.
\emph{Decide + local check} adds the local check with cases, and \emph{Decide + full check} checks all pairs instead.
\emph{Rules + local check} uses rule decisions with the local check and no language model.
A rule decision links a detection to an overlapping region of the same class and otherwise adds it.
\emph{Rules only} uses rule decisions without any check.
All variants receive the same detections, and the four language-model variants use the same language model and the same description of state, window and rules.

\section{Querying the world model}\label{sec:query}

Block~6 answers expert questions from the state.
A question is parsed into a logical form by template matching, and terms are resolved through the parent types of the ontology.
If template matching fails, a language model could translate the question into a Datalog or SQL query whose names are checked against the vocabulary. This step is planned.
If no parse succeeds, the engine reports that it cannot parse the question.
The engine supports four question types. They ask about existence, the class at a point, adjacency and area comparison.

The answer probability is computed over the weighted cases as $P=\sum_k w_k\,\mathbf{1}[\text{answer holds in case }k]$.
The engine answers \emph{unknown} if a term is unmapped, a needed proposition is unknown, or $P$ lies in $[0.3,0.7]$.
These thresholds assume calibrated probabilities.
Naming an unseen window that covers the unknown proposition is designed (Figure~\ref{fig:flow}), and multi-condition questions such as ``corn next to a road'' are planned.

\paragraph{Results.}
On the nine test streams, question accuracy is 0.625 for rewriting, 0.641 for deciding and 0.658 for rules only, with questions generated from the label maps.
In a preliminary experiment, a three-valued engine that may answer \emph{unknown} reaches 0.84--0.85 accuracy on the existence questions it answers (84--93\% of all questions), compared with 0.75--0.81 for a two-valued engine.
The three-valued engine also returns complete proof traces for existence questions.
However, the region that supports a correct answer is itself correct in only 18--40\% of existence answers. Answers backed by correct regions therefore need the evidence checks of \Sec{sec:fol}.

\section{Self-improvement}\label{sec:selfimprove}

Self-improvement has two parts in our design.
A root-cause-guided agent is designed to repair the system's configuration, including rules, ontology and graph parsing (Algorithm~\ref{alg:rca}).
A recursive self-improvement (RSI) round is designed to also update how the agent proposes and accepts edits, under continual-learning gates (Algorithm~\ref{alg:rsi}).
In the design, the agent edits the knowledge layer and runs rule mining, the parser and scoring through tool calls.

\subsection{Root-cause-guided agent}\label{sec:rca}
The agent's root-cause attribution is inspired by RoHa-SGG~\cite{kim2026rohasgg}.
The agent attributes each error to a component with an attribution tree.
An error with no overlapping candidate goes to perception, and a systematic failure of the parser (format, box scale, missing relation type) goes to graph parsing.
If a candidate exists but the choice was wrong, the error goes to the update.
A consistent fact that disagrees with evidence points to a missing evidence rule, and a flagged correct fact points to a wrong rule.
An unmapped query term or confusions concentrated inside one parent type go to the ontology, and a wrong fact that survives goes to memory.
Most errors that remain after logical checks are consistent and plausible (\Sec{sec:res-anatomy}), so the agent is designed to edit the representation (ontology and parsing) and not only the rules.

\begin{algobox}{Root-cause agent loop.}\label{alg:rca}
\item \kw{Input:} development streams $D$, check set $H$ (for example another band of the same scenes), final test $T$ never seen by the loop, configuration $\Phi$, log $L$
\item run the system on $D$ and collect errors $E$ against labels \cmt{without labels, disagreement across repeated views could serve as a proxy if it tracks error}
\item attribute each $e\in E$ to a root cause: perception $\{$missing, box, class, same parent$\}$ $|$ parsing $|$ missing rule $|$ wrong rule $|$ ontology $|$ memory
\item rank causes by their share of errors $\times$ how often past edits fixed them (from $L$)
\item \tagdesign{} a proposer writes typed edits $\Delta\Phi\in\{$add\_rule, edit\_ontology, fix\_parser, threshold, prompt, tool$\}$ for the top cause \cmt{proposer based on a language model, with a scripted baseline}
\item apply $\Delta\Phi$ to a sandbox copy via tool calls \cmt{rule edits are checked by rule mining, parser edits are re-scored on stored windows}
\item keep the edit if the gain on $D$ is $\geq\delta$, and promote it only if $H$ improves in $k$ of 3 scenes
\item guard against overfitting: read $H$ at most $n_H$ times, raise $\delta$ each round, require no drop on the regression set, and score $T$ once at the end
\item log $(\Delta\Phi$, cause, scores, decision$)$ to $L$
\end{algobox}

\paragraph{Results.}
In scene-graph generation on natural images, root-cause guidance made harness search more efficient than unguided search~\cite{kim2026rohasgg}.
On hyperspectral world-model errors, the loop has so far run only in preliminary experiments (\Sec{sec:res-proxy}).
In these experiments a root-cause round accepted one mined rule (a minimum size per class), with effects that differed between scenes.
Future work could run rounds with a proposer based on a language model and with parser and ontology edits enabled.

\subsection{Recursive self-improvement with continual learning}\label{sec:rsi}
An RSI round is designed to edit the deployed system and also the procedure that edits it (strategies and acceptance thresholds of the proposer), while protecting what earlier rounds achieved.
We assume that scenes arrive as a stream.
A regression suite would hold past scenes and tests of accepted rules, and a replay buffer would keep samples of past scenes.

\begin{algobox}{Recursive self-improvement round with continual learning.}\label{alg:rsi}
\item \kw{State:} deployed system $\Phi_t$; workspace with log $L$ and proposer configuration $\psi$ (strategies, acceptance $\delta$); regression suite $R$; scene stream $s_1,\dots,s_t$; replay buffer $B$
\item $\Delta\Phi\leftarrow$ Algorithm~\ref{alg:rca} with configuration $\psi$ on the current scene $s_t$
\item sandbox evaluation on $s_t\cup B$
\item gate: every test in $R$ passes (no past-scene drop $>\varepsilon$) $\wedge$ check-set gain in $k$ of 3 scenes
\item commit $\Phi_{t+1}\leftarrow\Phi_t\oplus\Delta\Phi$ with provenance (round, cause, evidence); add new tests to $R$
\item meta-update $\psi$: re-weight cause and edit types and $\delta$ by their acceptance and check-set gain
\item isolate edits with a per-scene rule namespace or LoRA slot, and prefer editing an existing rule or concept over adding one
\item \kw{metrics:} plasticity (gain on $s_t$), stability (forgetting on $s_{<t}$), backward and forward transfer
\end{algobox}

Recursive self-improvement is designed but not yet evaluated.

\section{Experiments}\label{sec:results}

This section reports four kinds of results.
They are the pre-registered system test (\Sec{sec:res-wm}), rule checks and repeated reads on single windows (\Sec{sec:res-p6}), a post-hoc analysis of the remaining errors (\Sec{sec:res-anatomy}) and preliminary experiments on blocks that do not yet run end to end (\Sec{sec:res-proxy}).
Perception and meta-learning results are in Sections~\ref{sec:perception} and~\ref{sec:meta}, and Table~\ref{tab:ledger} summarizes the main numbers.

\subsection{Rewriting versus deciding}\label{sec:res-wm}
\paragraph{Setup.}
We move through the test band of each public scene with overlapping $32{\times}32$ windows (stride 16) that have at least 30\% labelled pixels.
This gives 9 windows for Indian Pines, 106 for Salinas and 52 for Pavia University.
Each scene is visited in three orders (raster, reversed and random), which gives nine streams.
Streams of one scene share windows, so the unit of evidence is the scene.
All variants (\Sec{sec:update}) receive the same detections from parser P4.
After every window, the state is compared with the graph computed from the label map of the area seen so far.
\emph{State F1} pools three kinds of facts (regions with the same class and box IoU $\geq0.5$, class presence and adjacency) and is averaged over steps, then orders, then scenes.
The plan, code, settings and evidence weights were fixed before the test streams were scored once.
The rule fixed in advance counts a difference as a gain only if all three scenes move the same way.

\begin{table}[t]\centering\small
\caption{Results on the nine pre-registered test streams, averaged over three scenes. Tokens per window are output / input. Bold marks the best value in each column.}\label{tab:wm}
\begin{tabular}{@{}lcccccc@{}}
\toprule
Variant & \multicolumn{2}{c}{State F1} & Wrong regions & Question & Tokens & Pairs\\
 & all steps & last step & in state & accuracy & per window & checked\\
\midrule
Rewrite & 0.377 & 0.294 & 8.80 & 0.625 & 752 / 1,206 & --\\
Decide & \textbf{0.467} & 0.420 & 6.09 & 0.641 & 3.6 / 4,037 & --\\
Decide + local check & 0.447 & 0.382 & \textbf{5.27} & 0.632 & 3.5 / 3,693 & 60\\
Decide + full check & 0.456 & 0.420 & 5.57 & 0.643 & 3.6 / 3,779 & 322\\
Rules + local check & 0.452 & 0.422 & 10.36 & 0.651 & 0 & 253\\
Rules only & 0.452 & \textbf{0.424} & 11.72 & \textbf{0.658} & 0 & --\\
\bottomrule
\end{tabular}

\vspace{4pt}
\begin{tabular}{@{}lcccccc@{}}
\toprule
State F1 (all steps) per scene & Rewrite & Decide & \shortstack{Decide +\\local check} & \shortstack{Decide +\\full check} & \shortstack{Rules +\\local check} & \shortstack{Rules\\only}\\
\midrule
Indian Pines (9 windows) & 0.205 & 0.202 & 0.238 & 0.212 & 0.228 & 0.210\\
Salinas (106) & 0.419 & 0.620 & 0.533 & 0.584 & 0.519 & 0.536\\
Pavia University (52) & 0.506 & 0.579 & 0.570 & 0.573 & 0.610 & 0.610\\
\bottomrule
\end{tabular}
\end{table}

\begin{figure}[t]\centering
\includegraphics[width=\textwidth]{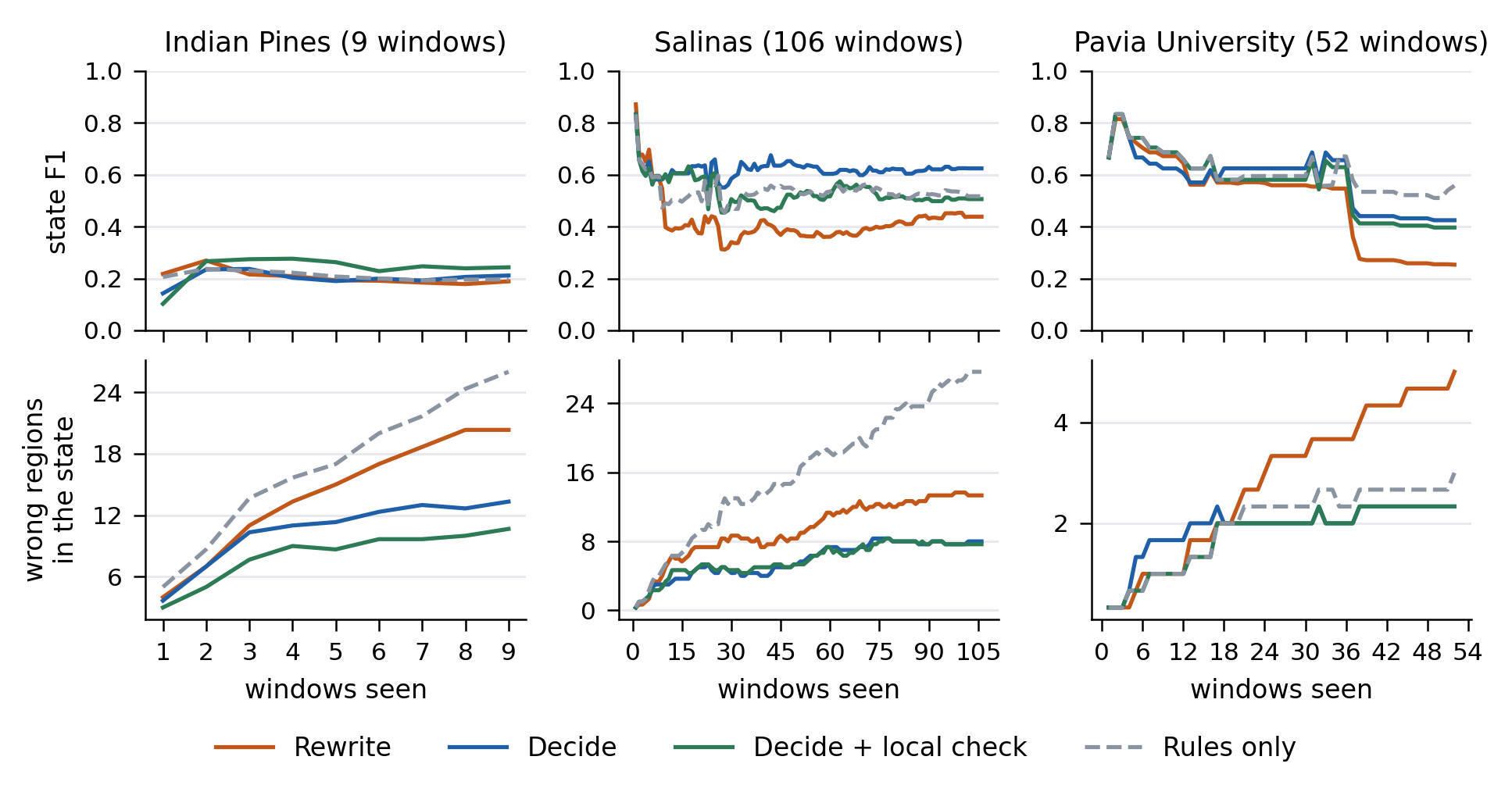}
\caption{State F1 (top) and wrong regions in the state (bottom) after each window, per scene, mean over the three orders. Both decision variants accumulate fewer wrong regions than rewriting and rules only.}\label{fig:curves}
\end{figure}

\paragraph{Deciding keeps fewer wrong facts than rewriting.}
Deciding holds fewer wrong regions than rewriting in all nine streams and all three scenes (6.1 against 8.8 on average, Figure~\ref{fig:curves}).
Its last-step state F1 is higher in all three scenes (8 of 9 streams).
On state F1 over all steps, deciding is higher by 0.090 on average (7 of 9 streams), with gains on Salinas ($+0.201$) and Pavia University ($+0.072$) and no change on Indian Pines ($-0.003$), the smallest scene.
By the rule fixed in advance, we therefore do not claim a general gain in state F1.
Deciding writes 3.6 output tokens per window instead of 752, while it reads 3.3 times more input tokens.
On one Salinas stream, rewriting took 5.6\,s per window and deciding 0.11\,s.
Rewriting slowed to 10.6\,s per window over the last ten windows as the graph grew.

\paragraph{Local check and rules.}
Adding the local check changes state F1 by $-0.020$, and the local and full checks give indistinguishable results.
The local check examines 60 region pairs per window instead of 322.
Both checks take under a millisecond at the current graph size, so the saving would matter mainly for larger graphs.
Compared with rule decisions, the language model keeps about half as many wrong regions (fewer in all scenes) but also drops some correct ones.
State F1 therefore ends up similar ($-0.005$), and rules answer questions slightly better.
Section~\ref{sec:res-anatomy} explains this pattern.

\paragraph{Run-to-run variation.}
Batched inference of the language model is not deterministic, so a rerun with identical settings does not reproduce the stored streams exactly.
We therefore reran all six variants five more times with the same code, model and settings.
The rule fixed before the reruns requires the gap between rewriting and deciding to be positive in every run and scene, and its smallest value to exceed the run-to-run range of both variants.
Over the six runs, wrong regions in the state are 9.30$\pm$0.38 for rewriting and 6.28$\pm$0.35 for deciding.
The gap is positive in every run and every scene.
Its smallest three-scene value is 2.40, against run-to-run ranges of 0.91 for rewriting and 0.95 for deciding, so the reduction of wrong facts exceeds the run-to-run variation.
State F1 over all steps is 0.453$\pm$0.009 for deciding against 0.391$\pm$0.009 for rewriting.
Among the decision variants, the differences are within run-to-run variation (state F1 0.438--0.490 across runs).
The two rule-based variants are deterministic and reproduce exactly.

\subsection{Rule checks and repeated reads}\label{sec:res-p6}
On the 44 test windows, we added a format check, logic repair, relations filled in from the boxes and a vote over 11 reads to a fixed parser.
Settings were chosen on 67 development windows, and the test was scored once.
These steps removed every rule violation, while accuracy stayed the same (mean F1 change $-0.002$ [$-0.053$, $+0.050$] for P4 and $+0.008$ [$-0.029$, $+0.050$] for P5).

\subsection{Analysis of remaining errors}\label{sec:res-anatomy}
To understand why the checks do not raise accuracy, we classified every wrong region in the most probable state, using stored outputs only.
We did this at every fifth step and at the last step of the nine test streams (105 time points).

\begin{table}[t]\centering\small
\caption{Types of wrong regions and how long they persist (post-hoc analysis of stored outputs). A wrong region counts as caught if it overlaps a region of another class (IoU $\geq0.6$) or is smaller than 10 px. The second figure also counts same-class merges. Survival is the share of wrong regions still present when the next window covers them.}\label{tab:anatomy}
\setlength{\tabcolsep}{4pt}
\begin{tabular}{@{}lccccccc@{}}
\toprule
Variant & Wrong & Wrong class, & (same & Wrong & Non-existent & Caught by & Survival when\\
 & regions & right place & parent) & box & region & consistency rules & viewed again\\
\midrule
Rewrite & 859 & 18\% & 61\% & 50\% & 32\% & 17\% / 32\% & 0.94\\
Decide & 537 & 30\% & 71\% & 36\% & 34\% & 1\% / 9\% & 0.91\\
Decide + local check & 521 & 29\% & 70\% & 36\% & 36\% & -- & 0.89\\
Decide + full check & 557 & 31\% & 74\% & 30\% & 39\% & -- & 0.90\\
Rules only & 1,328 & 17\% & 75\% & 27\% & 57\% & 3\% / 15\% & 0.90\\
\bottomrule
\end{tabular}
\end{table}

\paragraph{Most remaining errors are invisible to consistency rules.}
Rewriting produces errors that consistency rules can see (32\%), such as two regions of different classes in one place or duplicates.
Deciding removes most of them, and only 9\% of the wrong regions left by deciding trigger any rule (Table~\ref{tab:anatomy}).
What remains is plausible and consistent, such as a wrong class at the right place, a mismatched box or a region that does not exist.
Class confusions concentrate within a parent type (61--75\% against 0.33--0.54 by chance).

\paragraph{Wrong facts persist.}
A wrong region that is not viewed again cannot be corrected.
Even when the next window covers it, about 90\% persist (Table~\ref{tab:anatomy}).
Writing the number of wrong facts as $W_{t+1}\approx s\,W_t+b$ separates two levers.
Deciding lowers the birth rate $b$ (0.23 against 0.37 new wrong regions per window for rewriting), but the survival rate $s$ is high for all variants.
To keep errors bounded, a system must not only avoid creating wrong facts but also remove them.
Checks that compare facts with evidence, or looking again, can do this.
A rule set should therefore be judged by the share of actual errors it detects, which for our consistency rules is about one in ten after the decision update.

\subsection{Preliminary experiments}\label{sec:res-proxy}
We ran short preliminary experiments on the blocks that do not yet run end to end.
All of them replay stored outputs or rerun the loop on the same three public scenes, with a band split inside each scene and a reused test band.
Several primary metrics were chosen during or after the runs, as noted in Table~\ref{tab:proxy}.
These experiments therefore indicate trends rather than tested gains.

\begin{table}[t]\centering\small
\caption{Preliminary experiments. All use a band split within the same scenes and reuse the test band. The last column gives the main condition on each result.}\label{tab:proxy}
\begin{tabularx}{\textwidth}{@{}p{2.7cm} X p{3.4cm}@{}}
\toprule
Experiment & Result & Condition\\
\midrule
Evidence vs consistency checks & at matched false alarms ($\approx$0.2), share of wrong regions left by deciding that are found: consistency rules 9\%, full-band evidence classifier 60\% ($+0.51$ [0.37, 0.67], within-scene bootstrap); Indian Pines 0.81 vs 0.11, Salinas 0.66 vs 0.04, Pavia University 0.00 vs 0.34 & comparison at matched false alarms chosen after the test; 2 of 3 scenes\\
Repair actions & deleting flagged regions in the loop with rules only: wrong regions $11.72\rightarrow4.40$ (post-hoc); relabel to the evidence class: $11.72\rightarrow14.95$ (the relabelled region stops absorbing later detections) & the choice of repair action matters\\
MLN weight learning & region ECE pooled over scenes: fixed weights 0.655, learned 0.249, learned + mined rules 0.198 (better in Indian Pines and Salinas, worse in Pavia University); final state F1 0.378 against 0.420 for deciding & calibration improves in 2 of 3 scenes\\
Query engine (true/false/unknown) & accuracy on answered existence questions 0.84--0.85 against 0.75--0.81 for a two-valued engine & supporting region correct in 18--40\%\\
Weighted cases & keeping the second-best case adds $+0.004$ to $+0.017$ state F1 & requires calibrated probabilities\\
\bottomrule
\end{tabularx}
\end{table}

\paragraph{Evidence finds errors that consistency rules miss.}
The clearest preliminary result is that comparing a fact with the observed spectrum finds many more of the remaining wrong regions than consistency rules do.
At the same false-alarm rate, it finds 60\% instead of 9\% of the wrong regions left by deciding, in two of three scenes.
The corresponding numbers are 32\%$\rightarrow$56\% for rewriting and 15\%$\rightarrow$70\% for rules only.
The evidence model is a supervised classifier on all bands (103--204 bands, 5--25 thousand labels of the same scene), so it is a stronger sensor model than the parser's three PCA channels.
Used alone as a state, it reaches 0.341 state F1, so it complements the world model rather than replacing it.
On Pavia University the evidence model shares the parser's main confusion (Meadows versus Bare Soil) and finds no additional errors.
An evidence model is useful only where its errors differ from those of the parser.

\paragraph{Finding is not fixing.}
Relabelling flagged regions to the evidence class fixed only a few of them, and inside the loop it created new errors because the relabelled region no longer absorbed later detections.
Deleting all wrong regions with oracle knowledge lowers state F1 ($-0.005$ to $-0.075$), because wrong boxes still support true presence facts, while deleting only non-existent regions helps ($+0.013$ to $+0.080$).
A repair step should therefore choose among actions (relabel, shrink, split, delete or look again) and be scored by the new errors it creates, as designed in Algorithms~\ref{alg:evid} and~\ref{alg:decide}.

\paragraph{MLN and memory.}
Learning MLN weights improved calibration in two of three scenes (pooled region ECE $0.655\rightarrow0.198$), mostly through the evidence weights.
With one scene left out, learned shared weights still had lower ECE than fixed weights in two of three scenes.
State accuracy did not rise above the decision update.
Hand rules almost never fired on the candidates (1 of 1,043 for exclusion), which again points to perception as the bottleneck.
In an online preliminary experiment, the MLN-form engine and the Bayesian memory left the final state F1 within run-to-run variation (0.422 and 0.421 against 0.414 for the mean of three reruns of deciding).

\subsection{Summary of results}\label{sec:ledger}
Table~\ref{tab:ledger} summarizes the main results by kind of evidence.
\begin{table}[!h]\centering\small
\caption{Main results by kind of evidence. The conditions of each number are given in the listed section.}\label{tab:ledger}
\begin{tabularx}{\textwidth}{@{}p{2.3cm} X l@{}}
\toprule
Evidence & Result & Section\\
\midrule
System test & wrong regions in state 8.8 (rewrite) $\rightarrow$ 6.1 (decide), 9/9 streams; six runs: 9.3 $\rightarrow$ 6.3, gap larger than run-to-run range; state F1 0.377 $\rightarrow$ 0.467 (higher in 2/3 scenes), rules only 0.452 & \ref{sec:res-wm}\\
System test & 752 $\rightarrow$ 3.6 output tokens per window; 5.6\,s $\rightarrow$ 0.11\,s per window (one Salinas stream) & \ref{sec:res-wm}\\
System test & parser P4 node F1 0.623, relation F1 0.328 (44 windows); region precision 0.42 / recall 0.40 (67 development windows); 0.97 state F1 with perfect observations (development streams) & \ref{sec:parser}\\
System test & local check: similar state F1 ($-0.020$) with 60 instead of 322 pairs checked; single-window checks remove all rule violations & \ref{sec:res-wm}, \ref{sec:res-p6}\\
Post-hoc analysis & about 90\% of the decision update's wrong regions trigger no rule; about 90\% persist when viewed again & \ref{sec:res-anatomy}\\
Preliminary & evidence check finds 60\% instead of 9\% of wrong regions at matched false alarms (2/3 scenes); learned MLN weights: pooled region ECE 0.655 $\rightarrow$ 0.198 (2/3 scenes); three-valued queries: 0.84--0.85 accuracy on answered existence questions (two-valued 0.75--0.81) & \ref{sec:res-proxy}\\
Perception only & pixel question-answering accuracy 92.7 / 90.6 / 90.1 (standard split), 24.1 / 55.9 / 51.9 (spatially separated); VLM 3.64 items/s; retrieval R@5 10.6 / 11.7\% among 2,401 candidates, 67.3 / 68.2\% among 100 random candidates and 24.5 / 25.3\% with the 99 closest negatives & \ref{sec:perception}\\
Perception only & few-shot adaptation to unseen scenes: mixed pre-training $+4.2$ AA over the start ($+9.4$ at 20 steps); meta-objective no further gain ($-1.85$ [$-3.86$, $+0.21$]) & \ref{sec:meta}\\
\bottomrule
\end{tabularx}
\end{table}

\section{Limitations and future work}\label{sec:limits}

\paragraph{Findings for the design principles.}
The error analysis supports the second principle.
About nine in ten wrong regions left by the decision update trigger no consistency rule, and most class confusions stay inside one parent type (\Sec{sec:res-anatomy}).
A repair loop must therefore reach the ontology and the parser, not only the rules.
The preliminary experiments support the third principle.
Checks against the observed spectrum find far more errors than checks between facts (\Sec{sec:res-proxy}), so evidence from outside the state is a strong lever for correctness.
The first principle, that structure saves data, is the main target of future work.
With perfect observations, the update with rules only reaches a state F1 of 0.97 on development streams, against 0.38--0.47 with the parser's detections on the test streams (\Sec{sec:parser}).
Better perception should therefore translate directly into a better state.
Pre-training on other scenes already speeds up few-shot adaptation, and the meta-learning results suggest that class knowledge should come from the ontology and the knowledge bank rather than from the VLM (\Sec{sec:meta}).

\paragraph{Limitations.}
The system assumes static scenes and does not model change over time.
System-level test windows come from held-out bands of the scenes used to train the parser, so tests on new scenes remain to be done.
Evidence checks, MLN weight learning and the self-improvement loop have so far been tested only in preliminary experiments.

\paragraph{Future work.}
The next steps follow from these findings.
Evidence checks and repair actions should be scored by the errors they detect, remove and create.
Self-improvement rounds should also edit the ontology and the graph parser, and the knowledge bank should become updatable with provenance for each entry.
A decision model trained for the closed questions would provide calibrated probabilities.
Tests on unseen scenes and sensors, including comparisons with end-to-end models under small label budgets, and scenes that change over time are further directions.

\section*{Acknowledgments}
\addcontentsline{toc}{section}{Acknowledgments}
This work was supported by the Institute of Information \& Communications Technology Planning \& Evaluation (IITP) grant funded by the Korea government (MSIT) (No. RS-2025-25442405, Development of a Self-Learning World Model-Based AGI System for Hyperspectral Imaging).

{\footnotesize
\setlength{\bibsep}{1.5pt}
\phantomsection\addcontentsline{toc}{section}{References}
\bibliographystyle{unsrtnat}
\bibliography{references}

\begin{thebibliography}{96}
\providecommand{\natexlab}[1]{#1}
\providecommand{\url}[1]{\texttt{#1}}
\expandafter\ifx\csname urlstyle\endcsname\relax
  \providecommand{\doi}[1]{doi: #1}\else
  \providecommand{\doi}{doi: \begingroup \urlstyle{rm}\Url}\fi

\bibitem[Sinha et~al.(2026)Sinha, Arun, Goel, Staab, and
  Geiping]{sinha2026illusion}
Akshit Sinha, Arvindh Arun, Shashwat Goel, Steffen Staab, and Jonas Geiping.
\newblock {The Illusion of Diminishing Returns: Measuring Long Horizon
  Execution in LLMs}.
\newblock In \emph{International Conference on Learning Representations
  (ICLR)}, 2026.

\bibitem[Singh and Pawar(2026)]{singh2026snowball}
Prabhjot Singh and Bhushan Pawar.
\newblock {The Hallucination Snowball: Modeling Error Propagation as State
  Transitions in Multi-Agent LLM Pipelines}.
\newblock arXiv:2608.14588, 2026.
\newblock URL \url{https://arxiv.org/abs/2608.14588}.
\newblock ICML 2026 FAGEN Workshop.

\bibitem[Wang et~al.(2025)Wang, Hu, Jin, Miao, Yang, Xu, Qin, Ma, Sun, Li,
  et~al.]{hypersigma2025}
Di~Wang, Meiqi Hu, Yao Jin, Yuchun Miao, Jiaqi Yang, Yichu Xu, Xiaolei Qin,
  Jiaqi Ma, Lingyu Sun, Chenxing Li, et~al.
\newblock {HyperSIGMA: Hyperspectral Intelligence Comprehension Foundation
  Model}.
\newblock \emph{IEEE Transactions on Pattern Analysis and Machine
  Intelligence}, 47\penalty0 (8), 2025.
\newblock URL \url{https://arxiv.org/abs/2406.11519}.
\newblock arXiv:2406.11519.

\bibitem[Braham et~al.(2024)Braham, Albrecht, Mairal, Chanussot, Wang, and
  Zhu]{spectralearth2024}
Nassim Ait~Ali Braham, Conrad~M Albrecht, Julien Mairal, Jocelyn Chanussot,
  Yi~Wang, and Xiao~Xiang Zhu.
\newblock {SpectralEarth: Training Hyperspectral Foundation Models at Scale}.
\newblock arXiv:2408.08447, 2024.
\newblock URL \url{https://arxiv.org/abs/2408.08447}.

\bibitem[Li et~al.(2025)Li, Liu, Wang, Peng, Sun, Wang, Sun, Ke, Jiang, Lu,
  Zhao, and Zhong]{hyperfree2025}
Jingtao Li, Yingyi Liu, Xinyu Wang, Yunning Peng, Chen Sun, Shaoyu Wang,
  Zhendong Sun, Tian Ke, Xiao Jiang, Tangwei Lu, Anran Zhao, and Yanfei Zhong.
\newblock {HyperFree: A Channel-adaptive and Tuning-free Foundation Model for
  Hyperspectral Remote Sensing Imagery}.
\newblock In \emph{Proceedings of the IEEE/CVF Conference on Computer Vision
  and Pattern Recognition (CVPR)}, 2025.
\newblock URL \url{https://arxiv.org/abs/2503.21841}.
\newblock arXiv:2503.21841.

\bibitem[Ji et~al.(2025)Ji, Wang, Niu, Zhang, Mei, and Tan]{specaware2025}
Renjie Ji, Xue Wang, Chao Niu, Wen Zhang, Yong Mei, and Kun Tan.
\newblock {SpecAware: A Spectral-Content Aware Foundation Model for Unifying
  Multi-Sensor Learning in Hyperspectral Remote Sensing Mapping}.
\newblock arXiv:2510.27219, 2025.
\newblock URL \url{https://arxiv.org/abs/2510.27219}.

\bibitem[Si et~al.(2026)Si, Wang, Gao, Qin, Zhao, Zhang, Xu, Zhan, Wang, Liu,
  Du, and Zhang]{spex2025}
Dongchen Si, Di~Wang, Erzhong Gao, Xiaolei Qin, Liu Zhao, Jing Zhang, Minqiang
  Xu, Jianbo Zhan, Jianshe Wang, Lin Liu, Bo~Du, and Liangpei Zhang.
\newblock {SPEX: A Vision-Language Model for Land Cover Extraction on Spectral
  Remote Sensing Images}.
\newblock \emph{IEEE Transactions on Geoscience and Remote Sensing},
  64:\penalty0 1--16, 2026.
\newblock \doi{10.1109/TGRS.2026.3670308}.
\newblock URL \url{https://arxiv.org/abs/2508.05202}.
\newblock arXiv:2508.05202.

\bibitem[Wang et~al.(2024{\natexlab{a}})Wang, Zheng, Chen, Ma, and
  Zhong]{earthvqa2024}
Junjue Wang, Zhuo Zheng, Zihang Chen, Ailong Ma, and Yanfei Zhong.
\newblock {EarthVQA: Towards Queryable Earth via Relational Reasoning-Based
  Remote Sensing Visual Question Answering}.
\newblock In \emph{Proceedings of the AAAI Conference on Artificial
  Intelligence}, 2024{\natexlab{a}}.
\newblock URL \url{https://arxiv.org/abs/2312.12222}.
\newblock arXiv:2312.12222.

\bibitem[Li et~al.(2024{\natexlab{a}})Li, Ding, and Elhoseiny]{vrsbench2024}
Xiang Li, Jian Ding, and Mohamed Elhoseiny.
\newblock {VRSBench: A Versatile Vision-Language Benchmark Dataset for Remote
  Sensing Image Understanding}.
\newblock In \emph{Advances in Neural Information Processing Systems (NeurIPS),
  Datasets and Benchmarks Track}, 2024{\natexlab{a}}.
\newblock URL \url{https://arxiv.org/abs/2406.12384}.
\newblock arXiv:2406.12384.

\bibitem[Sun et~al.(2024)Sun, Yan, Deng, Liu, Jiang, Hou, Lu, Yao, Liu, Hao,
  and Yu]{recon1m2024}
Xian Sun, Qiwei Yan, Chubo Deng, Chenglong Liu, Yi~Jiang, Zhongyan Hou, Wanxuan
  Lu, Fanglong Yao, Xiaoyu Liu, Lingxiang Hao, and Hongfeng Yu.
\newblock {ReCon1M: A Large-scale Benchmark Dataset for Relation Comprehension
  in Remote Sensing Imagery}.
\newblock arXiv:2406.06028, 2024.
\newblock URL \url{https://arxiv.org/abs/2406.06028}.

\bibitem[Li et~al.(2024{\natexlab{b}})Li, Li, Zhang, Wang, and Zhang]{aug2024}
Yansheng Li, Kun Li, Yongjun Zhang, Linlin Wang, and Dingwen Zhang.
\newblock {AUG: A New Dataset and An Efficient Model for Aerial Image Urban
  Scene Graph Generation}.
\newblock arXiv:2404.07788, 2024{\natexlab{b}}.
\newblock URL \url{https://arxiv.org/abs/2404.07788}.

\bibitem[Wang et~al.(2026)Wang, Yang, Zhou, Zhong, Zhang, and Li]{tstar2026}
Linlin Wang, Xue Yang, Zhihuang Zhou, Zhenyu Zhong, Ruiyuan Zhang, and Yansheng
  Li.
\newblock {T-STAR: A Large-Scale Benchmark for Spatio-Temporal Panoptic Scene
  Graph Generation in Satellite Video}.
\newblock arXiv:2607.21228, 2026.
\newblock URL \url{https://arxiv.org/abs/2607.21228}.

\bibitem[Wang et~al.(2024{\natexlab{b}})Wang, Todd, Xiao, Yuan, Côté, Clark,
  and Jansen]{wang2024textsim}
Ruoyao Wang, Graham Todd, Ziang Xiao, Xingdi Yuan, Marc-Alexandre Côté, Peter
  Clark, and Peter Jansen.
\newblock {Can Language Models Serve as Text-Based World Simulators?}
\newblock In \emph{Proceedings of the Annual Meeting of the Association for
  Computational Linguistics (ACL)}, 2024{\natexlab{b}}.

\bibitem[Tang et~al.(2024)Tang, Key, and Ellis]{tang2024worldcoder}
Hao Tang, Darren Key, and Kevin Ellis.
\newblock {WorldCoder, a Model-Based LLM Agent: Building World Models by
  Writing Code and Interacting with the Environment}.
\newblock arXiv:2402.12275, 2024.
\newblock URL \url{https://arxiv.org/abs/2402.12275}.

\bibitem[Piriyakulkij et~al.(2025)Piriyakulkij, Liang, Tang, Weller, Kryven,
  and Ellis]{poeworld2025}
Wasu~Top Piriyakulkij, Yichao Liang, Hao Tang, Adrian Weller, Marta Kryven, and
  Kevin Ellis.
\newblock {PoE-World: Compositional World Modeling with Products of
  Programmatic Experts}.
\newblock arXiv:2505.10819, 2025.
\newblock URL \url{https://arxiv.org/abs/2505.10819}.

\bibitem[Guan et~al.(2023)Guan, Valmeekam, Sreedharan, and
  Kambhampati]{guan2023llmwm}
Lin Guan, Karthik Valmeekam, Sarath Sreedharan, and Subbarao Kambhampati.
\newblock {Leveraging Pre-trained Large Language Models to Construct and
  Utilize World Models for Model-based Task Planning}.
\newblock In \emph{Advances in Neural Information Processing Systems
  (NeurIPS)}, 2023.

\bibitem[Feng et~al.(2025)Feng, Wu, Lin, and You]{gwm2025}
Tao Feng, Yexin Wu, Guanyu Lin, and Jiaxuan You.
\newblock {Graph World Model}.
\newblock In \emph{Proceedings of the 42nd International Conference on Machine
  Learning (ICML), PMLR 267}, 2025.
\newblock URL \url{https://arxiv.org/abs/2507.10539}.
\newblock arXiv:2507.10539.

\bibitem[Ding et~al.(2026)Ding, Li, and Xie]{worldgraph2026}
Zezhong Ding, Yipeng Li, and Xike Xie.
\newblock {WorldGraph: Graph-Native World Modeling}.
\newblock arXiv:2609.34159, 2026.
\newblock URL \url{https://arxiv.org/abs/2609.34159}.

\bibitem[Zuo et~al.(2026)Zuo, Xiao, Sheng, Huang, Tu, Liu, Tang, Hu, Su, Lan,
  et~al.]{qwen2026agentworld}
Yuxin Zuo, Zikai Xiao, Li~Sheng, Fei Huang, Jianhong Tu, Yuxuan Liu, Tianyi
  Tang, Xiaomeng Hu, Yang Su, Qingfeng Lan, et~al.
\newblock {Qwen-AgentWorld: Language World Models for General Agents}.
\newblock arXiv:2606.24597, 2026.
\newblock URL \url{https://arxiv.org/abs/2606.24597}.

\bibitem[Anokhin et~al.(2025)Anokhin, Semenov, Sorokin, Evseev, Kravchenko,
  Burtsev, and Burnaev]{anokhin2025arigraph}
Petr Anokhin, Nikita Semenov, Artyom Sorokin, Dmitry Evseev, Andrey Kravchenko,
  Mikhail Burtsev, and Evgeny Burnaev.
\newblock {AriGraph: Learning Knowledge Graph World Models with Episodic Memory
  for LLM Agents}.
\newblock In \emph{Proceedings of the International Joint Conference on
  Artificial Intelligence (IJCAI)}, 2025.
\newblock URL \url{https://arxiv.org/abs/2407.04363}.

\bibitem[Wilie et~al.(2024)Wilie, Cahyawijaya, Ishii, He, and
  Fung]{beliefr2024}
Bryan Wilie, Samuel Cahyawijaya, Etsuko Ishii, Junxian He, and Pascale Fung.
\newblock {Belief Revision: The Adaptability of Large Language Models
  Reasoning}.
\newblock arXiv:2406.19764, 2024.
\newblock URL \url{https://arxiv.org/abs/2406.19764}.

\bibitem[Chattopadhayay and Halder(2026)]{beliefstate2026}
Arnab Chattopadhayay and Debdipta Halder.
\newblock {Belief-State Engine: Augmenting LLMs for Principled Planning Under
  Partial Observability}.
\newblock arXiv:2609.10036, 2026.
\newblock URL \url{https://arxiv.org/abs/2609.10036}.

\bibitem[Kim et~al.(2024)Kim, Kim, Kim, and won Hwang]{qube2024}
Minsoo Kim, Jongyoon Kim, Jihyuk Kim, and Seung won Hwang.
\newblock {QuBE: Question-based Belief Enhancement for Agentic LLM Reasoning}.
\newblock In \emph{Proceedings of the 2024 Conference on Empirical Methods in
  Natural Language Processing (EMNLP)}, pages 21403--21423, 2024.
\newblock URL \url{https://aclanthology.org/2024.emnlp-main.1193/}.

\bibitem[Sifa et~al.(2026)Sifa, Ramamurthy, Deußer, and
  Berghaus]{sifa2026jevtrust}
Rafet Sifa, Rajkumar Ramamurthy, Tobias Deußer, and David Berghaus.
\newblock {When Can You Trust a Jev Probability? Typed Decision Models as
  Measurements}.
\newblock arXiv:2612.07552, 2026.
\newblock URL \url{https://arxiv.org/abs/2612.07552}.

\bibitem[Song and Lee(2026)]{song2026wmdecision}
Yong~Hwi Song and Keon~Myung Lee.
\newblock {A World Model for LLM Agents: Comparing a Decision Model with
  General-Purpose LLMs}.
\newblock In \emph{Proceedings of the Korean Institute of Intelligent Systems
  (KIIS) Fall Conference}, volume~36, 2026.
\newblock URL \url{https://github.com/thddydgnl/jev-world-model}.

\bibitem[Yang et~al.(2026)Yang, Li, Zhang, Ma, Wang, Wei, Ye, Cai, Hariri,
  Chaudhary, and Han]{wang2026jevlimits}
Wang Yang, Xinpeng Li, Yanyan Zhang, Chuang Ma, Shouren Wang, Jianzhe Wei,
  Liqin Ye, Xiaoran Cai, Mohsen Hariri, Vipin Chaudhary, and Xiaotian Han.
\newblock {What Can't Jev Decide? Probing the Limits of One-Pass Decision
  Models}.
\newblock arXiv:2610.24929, 2026.
\newblock URL \url{https://arxiv.org/abs/2610.24929}.

\bibitem[Shen et~al.(2026)Shen, Zhang, Gao, Zeng, Hong, Chang, and
  Li]{shen2026wdm}
Bo~Shen, Junjie Zhang, Peijie Gao, Yongjie Zeng, Shixin Hong, Lifeng Chang, and
  Dehui Li.
\newblock {World Decision Model: Decision-Aware World Modeling for Reliable
  Long-Horizon Agents}.
\newblock arXiv:2612.00802, 2026.
\newblock URL \url{https://arxiv.org/abs/2612.00802}.

\bibitem[Sun et~al.(2026)Sun, Chen, Meng, Deng, Song, Jiang, Zhao, Xu, and
  Wen]{sun2026agentediting}
Shuang Sun, Guoxin Chen, Fanzhe Meng, Jia Deng, Huatong Song, Jinhao Jiang,
  Wayne~Xin Zhao, Hongteng Xu, and Ji-Rong Wen.
\newblock {Agent-Editing World Model: Rethinking World Modeling for LLM
  Agents}.
\newblock arXiv:2609.28416, 2026.
\newblock URL \url{https://arxiv.org/abs/2609.28416}.

\bibitem[Dziri et~al.(2023)Dziri, Lu, Sclar, Li, Jiang, Lin, West, Bhagavatula,
  Bras, Hwang, et~al.]{dziri2023faith}
Nouha Dziri, Ximing Lu, Melanie Sclar, Xiang~Lorraine Li, Liwei Jiang,
  Bill~Yuchen Lin, Peter West, Chandra Bhagavatula, Ronan~Le Bras, Jena~D.
  Hwang, et~al.
\newblock {Faith and Fate: Limits of Transformers on Compositionality}.
\newblock In \emph{Advances in Neural Information Processing Systems
  (NeurIPS)}, 2023.

\bibitem[Huang et~al.(2024)Huang, Chen, Mishra, Zheng, Yu, Song, and
  Zhou]{huang2024selfcorrect}
Jie Huang, Xinyun Chen, Swaroop Mishra, Huaixiu~Steven Zheng, Adams~Wei Yu,
  Xinying Song, and Denny Zhou.
\newblock {Large Language Models Cannot Self-Correct Reasoning Yet}.
\newblock In \emph{International Conference on Learning Representations
  (ICLR)}, 2024.

\bibitem[Hughes et~al.(2022)Hughes, Chang, and Carlone]{hughes2022hydra}
Nathan Hughes, Yun Chang, and Luca Carlone.
\newblock {Hydra: A Real-time Spatial Perception System for 3D Scene Graph
  Construction and Optimization}.
\newblock In \emph{Robotics: Science and Systems (RSS)}, 2022.

\bibitem[Gu et~al.(2023)Gu, Kuwajerwala, Morin, Jatavallabhula, Sen, Agarwal,
  Rivera, Paul, Ellis, Chellappa, et~al.]{gu2023conceptgraphs}
Qiao Gu, Alihusein Kuwajerwala, Sacha Morin, Krishna~Murthy Jatavallabhula,
  Bipasha Sen, Aditya Agarwal, Corban Rivera, William Paul, Kirsty Ellis, Rama
  Chellappa, et~al.
\newblock {ConceptGraphs: Open-Vocabulary 3D Scene Graphs for Perception and
  Planning}.
\newblock arXiv:2309.16650, 2023.
\newblock URL \url{https://arxiv.org/abs/2309.16650}.

\bibitem[Rana et~al.(2023)Rana, Haviland, Garg, Abou-Chakra, Reid, and
  Suenderhauf]{rana2023sayplan}
Krishan Rana, Jesse Haviland, Sourav Garg, Jad Abou-Chakra, Ian Reid, and Niko
  Suenderhauf.
\newblock {SayPlan: Grounding Large Language Models using 3D Scene Graphs for
  Scalable Robot Task Planning}.
\newblock In \emph{Conference on Robot Learning (CoRL)}, 2023.

\bibitem[Honerkamp et~al.(2024)Honerkamp, Büchner, Despinoy, Welschehold, and
  Valada]{momallm2024}
Daniel Honerkamp, Martin Büchner, Fabien Despinoy, Tim Welschehold, and
  Abhinav Valada.
\newblock {Language-Grounded Dynamic Scene Graphs for Interactive Object Search
  with Mobile Manipulation}.
\newblock \emph{IEEE Robotics and Automation Letters}, 2024.
\newblock \doi{10.1109/LRA.2024.3441495}.
\newblock URL \url{https://arxiv.org/abs/2403.08605}.
\newblock arXiv:2403.08605.

\bibitem[Yan et~al.(2024)Yan, Li, Wang, Wu, Wang, Zhu, Chen, and
  Liu]{yan2024dovsg}
Zhijie Yan, Shufei Li, Zuoxu Wang, Lixiu Wu, Han Wang, Jun Zhu, Lijiang Chen,
  and Jihong Liu.
\newblock {Dynamic Open-Vocabulary 3D Scene Graphs for Long-term
  Language-Guided Mobile Manipulation}.
\newblock arXiv:2410.11989, 2024.
\newblock URL \url{https://arxiv.org/abs/2410.11989}.

\bibitem[Herzog et~al.(2025)Herzog, Liu, and Wang]{dcsg2025}
Jonas Herzog, Jiangpin Liu, and Yue Wang.
\newblock {Domain-Conditioned Scene Graphs for State-Grounded Task Planning}.
\newblock In \emph{IEEE/RSJ International Conference on Intelligent Robots and
  Systems (IROS)}, 2025.
\newblock URL \url{https://arxiv.org/abs/2504.06661}.
\newblock arXiv:2504.06661.

\bibitem[Pan et~al.(2023)Pan, Albalak, Wang, and Wang]{pan2023logiclm}
Liangming Pan, Alon Albalak, Xinyi Wang, and William~Yang Wang.
\newblock {Logic-LM: Empowering Large Language Models with Symbolic Solvers for
  Faithful Logical Reasoning}.
\newblock In \emph{Findings of the Association for Computational Linguistics:
  EMNLP 2023}, 2023.

\bibitem[Olausson et~al.(2023)Olausson, Gu, Lipkin, Zhang, Solar-Lezama,
  Tenenbaum, and Levy]{olausson2023linc}
Theo~X. Olausson, Alex Gu, Benjamin Lipkin, Cedegao~E. Zhang, Armando
  Solar-Lezama, Joshua~B. Tenenbaum, and Roger Levy.
\newblock {LINC: A Neurosymbolic Approach for Logical Reasoning by Combining
  Language Models with First-Order Logic Provers}.
\newblock In \emph{Proceedings of the 2023 Conference on Empirical Methods in
  Natural Language Processing (EMNLP)}, 2023.

\bibitem[Manhaeve et~al.(2018)Manhaeve, Dumančić, Kimmig, Demeester, and
  Raedt]{manhaeve2018deepproblog}
Robin Manhaeve, Sebastijan Dumančić, Angelika Kimmig, Thomas Demeester, and
  Luc~De Raedt.
\newblock {DeepProbLog: Neural Probabilistic Logic Programming}.
\newblock In \emph{Advances in Neural Information Processing Systems
  (NeurIPS)}, 2018.

\bibitem[Li et~al.(2023{\natexlab{a}})Li, Huang, and Naik]{li2023scallop}
Ziyang Li, Jiani Huang, and Mayur Naik.
\newblock {Scallop: A Language for Neurosymbolic Programming}.
\newblock arXiv:2304.04812, 2023{\natexlab{a}}.
\newblock URL \url{https://arxiv.org/abs/2304.04812}.

\bibitem[Petersen et~al.(2022)Petersen, Borgelt, Kuehne, and
  Deussen]{petersen2022difflogic}
Felix Petersen, Christian Borgelt, Hilde Kuehne, and Oliver Deussen.
\newblock {Deep Differentiable Logic Gate Networks}.
\newblock In \emph{Advances in Neural Information Processing Systems
  (NeurIPS)}, 2022.

\bibitem[Xu et~al.(2018)Xu, Zhang, Friedman, Liang, and Van~den
  Broeck]{xu2018semanticloss}
Jingyi Xu, Zilu Zhang, Tal Friedman, Yitao Liang, and Guy Van~den Broeck.
\newblock A semantic loss function for deep learning with symbolic knowledge.
\newblock In \emph{Proceedings of the 35th International Conference on Machine
  Learning (ICML)}, 2018.
\newblock URL \url{https://arxiv.org/abs/1711.11157}.

\bibitem[Calanzone et~al.(2024)Calanzone, Teso, and Vergari]{lococo2024}
Diego Calanzone, Stefano Teso, and Antonio Vergari.
\newblock {Logically Consistent Language Models via Neuro-Symbolic
  Integration}.
\newblock arXiv:2409.13724, 2024.
\newblock URL \url{https://arxiv.org/abs/2409.13724}.

\bibitem[Huang et~al.(2025)Huang, Li, Naik, and Lim]{huang2025laser}
Jiani Huang, Ziyang Li, Mayur Naik, and Ser-Nam Lim.
\newblock {LASER: A Neuro-Symbolic Framework for Learning Spatio-Temporal Scene
  Graphs with Weak Supervision}.
\newblock In \emph{International Conference on Learning Representations
  (ICLR)}, 2025.

\bibitem[Eiter et~al.(2024)Eiter, Hadl, Higuera, and Oetsch]{declkd2024}
Thomas Eiter, Jan Hadl, Nelson Higuera, and Johannes Oetsch.
\newblock {Declarative Knowledge Distillation from Large Language Models for
  Visual Question Answering Datasets}.
\newblock arXiv:2410.09428, 2024.
\newblock URL \url{https://arxiv.org/abs/2410.09428}.

\bibitem[Ruiz et~al.(2026)Ruiz, Hofmarcher, and
  Leoveanu-Condrei]{aspdistill2026}
Nelson~Higuera Ruiz, Markus Hofmarcher, and Claudiu Leoveanu-Condrei.
\newblock {Distilling Answer Set Programming Theories from Large Language
  Models}.
\newblock In \emph{International Conference on Neural-Symbolic Learning and
  Reasoning (NeSy)}, 2026.
\newblock URL \url{https://arxiv.org/abs/2607.28086}.
\newblock arXiv:2607.28086.

\bibitem[Chen et~al.(2024{\natexlab{a}})Chen, Li, Yang, Yu, Lin, and
  He]{automanual2024}
Minghao Chen, Yihang Li, Yanting Yang, Shiyu Yu, Binbin Lin, and Xiaofei He.
\newblock {AutoManual: Constructing Instruction Manuals by LLM Agents via
  Interactive Environmental Learning}.
\newblock In \emph{Advances in Neural Information Processing Systems
  (NeurIPS)}, 2024{\natexlab{a}}.
\newblock URL \url{https://arxiv.org/abs/2405.16247}.
\newblock arXiv:2405.16247.

\bibitem[Richardson and Domingos(2006)]{richardson2006mln}
Matthew Richardson and Pedro Domingos.
\newblock {Markov Logic Networks}.
\newblock \emph{Machine Learning}, 62:\penalty0 107--136, 2006.

\bibitem[Bach et~al.(2017)Bach, Broecheler, Huang, and Getoor]{bach2017hlmrf}
Stephen~H. Bach, Matthias Broecheler, Bert Huang, and Lise Getoor.
\newblock {Hinge-Loss Markov Random Fields and Probabilistic Soft Logic}.
\newblock \emph{Journal of Machine Learning Research}, 18\penalty0 (109), 2017.

\bibitem[Shimizu et~al.(2024)Shimizu, Stephe, Barua, Cai, Christou, Currier,
  Dalal, Fisher, Hitzler, Janowicz, et~al.]{knowwheregraph2024}
Cogan Shimizu, Shirly Stephe, Adrita Barua, Ling Cai, Antrea Christou, Kitty
  Currier, Abhilekha Dalal, Colby~K. Fisher, Pascal Hitzler, Krzysztof
  Janowicz, et~al.
\newblock {The KnowWhereGraph Ontology}.
\newblock arXiv:2410.13948, 2024.
\newblock URL \url{https://arxiv.org/abs/2410.13948}.

\bibitem[Lippolis et~al.(2025)Lippolis, Saeedizade, Keskisärkkä, Gangemi,
  Blomqvist, and Nuzzolese]{oeassist2025}
Anna~Sofia Lippolis, Mohammad~Javad Saeedizade, Robin Keskisärkkä, Aldo
  Gangemi, Eva Blomqvist, and Andrea~Giovanni Nuzzolese.
\newblock {Large Language Models Assisting Ontology Evaluation}.
\newblock arXiv:2507.14552, 2025.
\newblock URL \url{https://arxiv.org/abs/2507.14552}.

\bibitem[Haffoudhi et~al.(2026)Haffoudhi, Suchanek, and Holzenberger]{lela2026}
Samy Haffoudhi, Fabian~M. Suchanek, and Nils Holzenberger.
\newblock {LELA: an LLM-based Entity Linking Approach with Zero-Shot Domain
  Adaptation}.
\newblock In \emph{International Semantic Web Conference (ISWC)}, 2026.
\newblock URL \url{https://arxiv.org/abs/2601.05192}.
\newblock arXiv:2601.05192.

\bibitem[Caufield et~al.(2024)Caufield, Hegde, Emonet, Harris, Joachimiak,
  Matentzoglu, Kim, Moxon, Reese, Haendel, Robinson, and
  Mungall]{caufield2024spires}
J.~Harry Caufield, Harshad Hegde, Vincent Emonet, Nomi~L. Harris, Marcin~P.
  Joachimiak, Nicolas Matentzoglu, HyeongSik Kim, Sierra Moxon, Justin~T.
  Reese, Melissa~A. Haendel, Peter~N. Robinson, and Christopher~J. Mungall.
\newblock {Structured Prompt Interrogation and Recursive Extraction of
  Semantics (SPIRES): a method for populating knowledge bases using zero-shot
  learning}.
\newblock \emph{Bioinformatics}, 40\penalty0 (3):\penalty0 btae104, 2024.

\bibitem[Edge et~al.(2024)Edge, Trinh, Cheng, Bradley, Chao, Mody, Truitt,
  Metropolitansky, Ness, and Larson]{edge2024graphrag}
Darren Edge, Ha~Trinh, Newman Cheng, Joshua Bradley, Alex Chao, Apurva Mody,
  Steven Truitt, Dasha Metropolitansky, Robert~Osazuwa Ness, and Jonathan
  Larson.
\newblock {From Local to Global: A Graph RAG Approach to Query-Focused
  Summarization}.
\newblock arXiv:2404.16130, 2024.
\newblock URL \url{https://arxiv.org/abs/2404.16130}.

\bibitem[Guo et~al.(2024)Guo, Xia, Yu, Ao, and Huang]{lightrag2025}
Zirui Guo, Lianghao Xia, Yanhua Yu, Tu~Ao, and Chao Huang.
\newblock {LightRAG: Simple and Fast Retrieval-Augmented Generation}.
\newblock arXiv:2410.05779, 2024.
\newblock URL \url{https://arxiv.org/abs/2410.05779}.

\bibitem[Gutiérrez et~al.(2024)Gutiérrez, Shu, Gu, Yasunaga, and
  Su]{hipporag2024}
Bernal~Jiménez Gutiérrez, Yiheng Shu, Yu~Gu, Michihiro Yasunaga, and Yu~Su.
\newblock {HippoRAG: Neurobiologically Inspired Long-Term Memory for Large
  Language Models}.
\newblock In \emph{Advances in Neural Information Processing Systems
  (NeurIPS)}, 2024.
\newblock URL \url{https://arxiv.org/abs/2405.14831}.
\newblock arXiv:2405.14831.

\bibitem[Wen et~al.(2026)Wen, Lin, Qu, Li, Liao, Li, and Lin]{rsrag2025}
Congcong Wen, Yiting Lin, Xiaokang Qu, Nan Li, Yong Liao, Xiang Li, and Hui
  Lin.
\newblock {Remote Sensing Retrieval-Augmented Generation: Bridging Remote
  Sensing Imagery and Comprehensive Knowledge with a Multimodal Dataset and
  Retrieval-Augmented Generation Model}.
\newblock \emph{IEEE Geoscience and Remote Sensing Magazine}, 14\penalty0
  (2):\penalty0 85--103, 2026.
\newblock \doi{10.1109/MGRS.2025.3645852}.
\newblock URL \url{https://arxiv.org/abs/2504.04988}.
\newblock arXiv:2504.04988.

\bibitem[Romera-Paredes et~al.(2024)Romera-Paredes, Barekatain, Novikov, Balog,
  Kumar, Dupont, Ruiz, Ellenberg, Wang, Fawzi, Kohli, and Fawzi]{funsearch2024}
Bernardino Romera-Paredes, Mohammadamin Barekatain, Alexander Novikov, Matej
  Balog, M.~Pawan Kumar, Emilien Dupont, Francisco J.~R. Ruiz, Jordan~S.
  Ellenberg, Pengming Wang, Omar Fawzi, Pushmeet Kohli, and Alhussein Fawzi.
\newblock {Mathematical discoveries from program search with large language
  models}.
\newblock \emph{Nature}, 625:\penalty0 468--475, 2024.
\newblock URL \url{https://www.nature.com/articles/s41586-023-06924-6}.

\bibitem[Zhang et~al.(2025)Zhang, Hu, Lu, Lange, and Clune]{dgm2025}
Jenny Zhang, Shengran Hu, Cong Lu, Robert Lange, and Jeff Clune.
\newblock {Darwin G{\"o}del Machine: Open-Ended Evolution of Self-Improving
  Agents}.
\newblock arXiv:2505.22954, 2025.
\newblock URL \url{https://arxiv.org/abs/2505.22954}.

\bibitem[Yin et~al.(2025)Yin, Wang, Pan, Lin, Wan, and Wang]{godelagent2025}
Xunjian Yin, Xinyi Wang, Liangming Pan, Li~Lin, Xiaojun Wan, and William~Yang
  Wang.
\newblock {G{\"o}del Agent: A Self-Referential Agent Framework for Recursively
  Self-Improvement}.
\newblock In \emph{Proceedings of the Annual Meeting of the Association for
  Computational Linguistics (ACL)}, 2025.
\newblock URL \url{https://arxiv.org/abs/2410.04444}.
\newblock arXiv:2410.04444.

\bibitem[Zelikman et~al.(2024)Zelikman, Lorch, Mackey, and Kalai]{stop2024}
Eric Zelikman, Eliana Lorch, Lester Mackey, and Adam~Tauman Kalai.
\newblock {Self-Taught Optimizer (STOP): Recursively Self-Improving Code
  Generation}.
\newblock In \emph{Conference on Language Modeling (COLM)}, 2024.
\newblock URL \url{https://arxiv.org/abs/2310.02304}.
\newblock arXiv:2310.02304.

\bibitem[Agrawal et~al.(2026)Agrawal, Tan, Soylu, Ziems, Khare, Opsahl-Ong,
  Singhvi, Shandilya, Ryan, Jiang, et~al.]{gepa2026}
Lakshya~A Agrawal, Shangyin Tan, Dilara Soylu, Noah Ziems, Rishi Khare, Krista
  Opsahl-Ong, Arnav Singhvi, Herumb Shandilya, Michael~J Ryan, Meng Jiang,
  et~al.
\newblock {GEPA: Reflective Prompt Evolution Can Outperform Reinforcement
  Learning}.
\newblock In \emph{International Conference on Learning Representations
  (ICLR)}, 2026.
\newblock URL \url{https://arxiv.org/abs/2507.19457}.
\newblock arXiv:2507.19457.

\bibitem[Wang et~al.(2024{\natexlab{c}})Wang, Liu, Zhang, Zhong, Wang, Yin,
  Fan, Wu, and Wen]{rcagent2024}
Zefan Wang, Zichuan Liu, Yingying Zhang, Aoxiao Zhong, Jihong Wang, Fengbin
  Yin, Lunting Fan, Lingfei Wu, and Qingsong Wen.
\newblock {RCAgent: Cloud Root Cause Analysis by Autonomous Agents with
  Tool-Augmented Large Language Models}.
\newblock In \emph{Proceedings of the ACM International Conference on
  Information and Knowledge Management (CIKM)}, 2024{\natexlab{c}}.
\newblock URL \url{https://arxiv.org/abs/2310.16340}.
\newblock arXiv:2310.16340.

\bibitem[Kim et~al.(2026)Kim, Choi, An, Lee, and Jin]{kim2026rohasgg}
Jee~Eun Kim, Donghyeon Choi, Sangjune An, Hae~Beom Lee, and Kyong~Hwan Jin.
\newblock {Fix Where It Fails: Root-Cause-Guided Agentic Harness Optimization
  for Scene Graph Generation}.
\newblock arXiv:2611.27529, 2026.
\newblock URL \url{https://arxiv.org/abs/2611.27529}.

\bibitem[Zhao et~al.(2026)Zhao, Kang, Feng, Levine, and Song]{intuitor2026}
Xuandong Zhao, Zhewei Kang, Aosong Feng, Sergey Levine, and Dawn Song.
\newblock {Learning to Reason without External Rewards}.
\newblock In \emph{International Conference on Learning Representations
  (ICLR)}, 2026.
\newblock URL \url{https://arxiv.org/abs/2505.19590}.
\newblock arXiv:2505.19590.

\bibitem[Zuo et~al.(2025)Zuo, Zhang, Sheng, Qu, Cui, Zhu, Li, Zhang, Long, Hua,
  et~al.]{ttrl2025}
Yuxin Zuo, Kaiyan Zhang, Li~Sheng, Shang Qu, Ganqu Cui, Xuekai Zhu, Haozhan Li,
  Yuchen Zhang, Xinwei Long, Ermo Hua, et~al.
\newblock {TTRL: Test-Time Reinforcement Learning}.
\newblock In \emph{Advances in Neural Information Processing Systems
  (NeurIPS)}, 2025.
\newblock URL \url{https://arxiv.org/abs/2504.16084}.
\newblock arXiv:2504.16084.

\bibitem[Shao et~al.(2025)Shao, Li, Xin, Geng, Wang, Oh, Du, Lambert, Min,
  Krishna, et~al.]{spuriousrewards2025}
Rulin Shao, Shuyue~Stella Li, Rui Xin, Scott Geng, Yiping Wang, Sewoong Oh,
  Simon~Shaolei Du, Nathan Lambert, Sewon Min, Ranjay Krishna, et~al.
\newblock {Spurious Rewards: Rethinking Training Signals in RLVR}.
\newblock arXiv:2506.10947, 2025.
\newblock URL \url{https://arxiv.org/abs/2506.10947}.

\bibitem[Lopez-Paz and Ranzato(2017)]{gem2017}
David Lopez-Paz and Marc'Aurelio Ranzato.
\newblock {Gradient Episodic Memory for Continual Learning}.
\newblock In \emph{Advances in Neural Information Processing Systems
  (NeurIPS)}, 2017.
\newblock URL \url{https://arxiv.org/abs/1706.08840}.
\newblock arXiv:1706.08840.

\bibitem[Wang et~al.(2023)Wang, Chen, Ge, Xia, Bao, Zheng, Zhang, Gui, and
  Huang]{olora2023}
Xiao Wang, Tianze Chen, Qiming Ge, Han Xia, Rong Bao, Rui Zheng, Qi~Zhang, Tao
  Gui, and Xuanjing Huang.
\newblock {Orthogonal Subspace Learning for Language Model Continual Learning}.
\newblock In \emph{Findings of the Association for Computational Linguistics:
  EMNLP 2023}, 2023.
\newblock URL \url{https://arxiv.org/abs/2310.14152}.
\newblock arXiv:2310.14152.

\bibitem[Yadav et~al.(2023)Yadav, Tam, Choshen, Raffel, and Bansal]{ties2023}
Prateek Yadav, Derek Tam, Leshem Choshen, Colin Raffel, and Mohit Bansal.
\newblock {TIES-Merging: Resolving Interference When Merging Models}.
\newblock In \emph{Advances in Neural Information Processing Systems
  (NeurIPS)}, 2023.
\newblock URL \url{https://arxiv.org/abs/2306.01708}.
\newblock arXiv:2306.01708.

\bibitem[Chen et~al.(2024{\natexlab{b}})Chen, Zhu, Luo, Shen, Gao, and
  Song]{coin2024}
Cheng Chen, Junchen Zhu, Xu~Luo, Hengtao Shen, Lianli Gao, and Jingkuan Song.
\newblock {CoIN: A Benchmark of Continual Instruction tuNing for Multimodel
  Large Language Model}.
\newblock arXiv:2403.08350, 2024{\natexlab{b}}.
\newblock URL \url{https://arxiv.org/abs/2403.08350}.

\bibitem[Huo and Tang(2025)]{mllmclsurvey2025}
Yukang Huo and Hao Tang.
\newblock {When Continue Learning Meets Multimodal Large Language Model: A
  Survey}.
\newblock arXiv:2503.01887, 2025.
\newblock URL \url{https://arxiv.org/abs/2503.01887}.
\newblock Survey.

\bibitem[Finn et~al.(2017)Finn, Abbeel, and Levine]{finn2017maml}
Chelsea Finn, Pieter Abbeel, and Sergey Levine.
\newblock Model-agnostic meta-learning for fast adaptation of deep networks.
\newblock In \emph{Proceedings of the 34th International Conference on Machine
  Learning (ICML)}, 2017.
\newblock URL \url{https://arxiv.org/abs/1703.03400}.

\bibitem[Nichol et~al.(2018)Nichol, Achiam, and Schulman]{nichol2018reptile}
Alex Nichol, Joshua Achiam, and John Schulman.
\newblock On first-order meta-learning algorithms.
\newblock arXiv:1803.02999, 2018.
\newblock URL \url{https://arxiv.org/abs/1803.02999}.

\bibitem[Cheng et~al.(2023)Cheng, Song, Xue, Wang, Sun, Ge, and
  Shan]{metaadapter2023}
Cheng Cheng, Lin Song, Ruoyi Xue, Hang Wang, Hongbin Sun, Yixiao Ge, and Ying
  Shan.
\newblock {Meta-Adapter: An Online Few-shot Learner for Vision-Language Model}.
\newblock In \emph{Advances in Neural Information Processing Systems
  (NeurIPS)}, 2023.
\newblock URL \url{https://arxiv.org/abs/2311.03774}.
\newblock arXiv:2311.03774.

\bibitem[Baumgardner et~al.(2015)Baumgardner, Biehl, and
  Landgrebe]{baumgardner2015indianpines}
Marion~F. Baumgardner, Larry~L. Biehl, and David~A. Landgrebe.
\newblock {220 Band AVIRIS Hyperspectral Image Data Set: June 12, 1992 Indian
  Pine Test Site 3}.
\newblock Purdue University Research Repository, 2015.

\bibitem[{Grupo de Inteligencia Computacional (GIC),
  UPV/EHU}(2026)]{ehu_scenes}
{Grupo de Inteligencia Computacional (GIC), UPV/EHU}.
\newblock {Hyperspectral Remote Sensing Scenes}.
\newblock
  \url{https://www.ehu.eus/ccwintco/index.php/Hyperspectral_Remote_Sensing_Scenes},
  2026.
\newblock Distribution page of the Salinas, Pavia University and Pavia Centre
  scenes, accessed 2026.

\bibitem[Ham et~al.(2005)Ham, Chen, Crawford, and Ghosh]{ham2005rf}
Jisoo Ham, Yangchi Chen, Melba~M. Crawford, and Joydeep Ghosh.
\newblock {Investigation of the Random Forest Framework for Classification of
  Hyperspectral Data}.
\newblock \emph{IEEE Transactions on Geoscience and Remote Sensing},
  43\penalty0 (3), 2005.
\newblock \doi{10.1109/TGRS.2004.842481}.

\bibitem[Karantzalos et~al.(2018)]{karantzalos2018hyrank}
Konstantinos Karantzalos et~al.
\newblock {HyRANK Hyperspectral Satellite Dataset I}.
\newblock Zenodo, 2018.

\bibitem[Liu et~al.(2023)Liu, Li, Wu, and Lee]{liu2023llava}
Haotian Liu, Chunyuan Li, Qingyang Wu, and Yong~Jae Lee.
\newblock Visual instruction tuning.
\newblock In \emph{Advances in Neural Information Processing Systems
  (NeurIPS)}, 2023.
\newblock URL \url{https://arxiv.org/abs/2304.08485}.

\bibitem[Liu et~al.(2024)Liu, Li, Li, and Lee]{liu2024llava15}
Haotian Liu, Chunyuan Li, Yuheng Li, and Yong~Jae Lee.
\newblock Improved baselines with visual instruction tuning.
\newblock In \emph{Proceedings of the IEEE/CVF Conference on Computer Vision
  and Pattern Recognition (CVPR)}, 2024.
\newblock URL \url{https://arxiv.org/abs/2310.03744}.

\bibitem[Chiang et~al.(2023)Chiang, Li, Lin, Sheng, Wu, Zhang, Zheng, Zhuang,
  Zhuang, Gonzalez, Stoica, and Xing]{chiang2023vicuna}
Wei-Lin Chiang, Zhuohan Li, Zi~Lin, Ying Sheng, Zhanghao Wu, Hao Zhang, Lianmin
  Zheng, Siyuan Zhuang, Yonghao Zhuang, Joseph~E. Gonzalez, Ion Stoica, and
  Eric~P. Xing.
\newblock {Vicuna: An Open-Source Chatbot Impressing GPT-4 with 90\% ChatGPT
  Quality}.
\newblock LMSYS blog, 2023.
\newblock URL \url{https://lmsys.org/blog/2023-03-30-vicuna/}.

\bibitem[Radford et~al.(2021)Radford, Kim, Hallacy, Ramesh, Goh, Agarwal,
  Sastry, Askell, Mishkin, Clark, Krueger, and Sutskever]{radford2021clip}
Alec Radford, Jong~Wook Kim, Chris Hallacy, Aditya Ramesh, Gabriel Goh,
  Sandhini Agarwal, Girish Sastry, Amanda Askell, Pamela Mishkin, Jack Clark,
  Gretchen Krueger, and Ilya Sutskever.
\newblock {Learning Transferable Visual Models From Natural Language
  Supervision}.
\newblock In \emph{Proceedings of the International Conference on Machine
  Learning (ICML)}, 2021.
\newblock arXiv:2103.00020.

\bibitem[Hu et~al.(2022)Hu, Shen, Wallis, Allen-Zhu, Li, Wang, Wang, and
  Chen]{hu2022lora}
Edward~J. Hu, Yelong Shen, Phillip Wallis, Zeyuan Allen-Zhu, Yuanzhi Li, Shean
  Wang, Lu~Wang, and Weizhu Chen.
\newblock {LoRA}: Low-rank adaptation of large language models.
\newblock In \emph{International Conference on Learning Representations
  (ICLR)}, 2022.
\newblock URL \url{https://arxiv.org/abs/2106.09685}.

\bibitem[Lu et~al.(2022)Lu, Mishra, Xia, Qiu, Chang, Zhu, Tafjord, Clark, and
  Kalyan]{lu2022scienceqa}
Pan Lu, Swaroop Mishra, Tony Xia, Liang Qiu, Kai-Wei Chang, Song-Chun Zhu,
  Oyvind Tafjord, Peter Clark, and Ashwin Kalyan.
\newblock {Learn to Explain: Multimodal Reasoning via Thought Chains for
  Science Question Answering}.
\newblock In \emph{Advances in Neural Information Processing Systems
  (NeurIPS)}, 2022.
\newblock arXiv:2209.09513.

\bibitem[Singh et~al.(2019)Singh, Natarajan, Shah, Jiang, Chen, Batra, Parikh,
  and Rohrbach]{singh2019textvqa}
Amanpreet Singh, Vivek Natarajan, Meet Shah, Yu~Jiang, Xinlei Chen, Dhruv
  Batra, Devi Parikh, and Marcus Rohrbach.
\newblock {Towards VQA Models That Can Read}.
\newblock In \emph{Proceedings of the IEEE/CVF Conference on Computer Vision
  and Pattern Recognition (CVPR)}, 2019.
\newblock arXiv:1904.08920.

\bibitem[Li et~al.(2023{\natexlab{b}})Li, Du, Zhou, Wang, Zhao, and
  Wen]{li2023pope}
Yifan Li, Yifan Du, Kun Zhou, Jinpeng Wang, Wayne~Xin Zhao, and Ji-Rong Wen.
\newblock {Evaluating Object Hallucination in Large Vision-Language Models}.
\newblock In \emph{Proceedings of the Conference on Empirical Methods in
  Natural Language Processing (EMNLP)}, 2023{\natexlab{b}}.
\newblock arXiv:2305.10355.

\bibitem[Loshchilov and Hutter(2019)]{loshchilov2019adamw}
Ilya Loshchilov and Frank Hutter.
\newblock {Decoupled Weight Decay Regularization}.
\newblock In \emph{International Conference on Learning Representations
  (ICLR)}, 2019.
\newblock arXiv:1711.05101.

\bibitem[Bai et~al.(2025)]{qwen3vl}
Shuai Bai et~al.
\newblock {Qwen3-VL Technical Report}.
\newblock arXiv:2511.21631, 2025.

\bibitem[{Qwen Team}(2026)]{qwen4_35b_a3b}
{Qwen Team}.
\newblock {Qwen4-35B-A3B}.
\newblock Hugging Face model card, Qwen/Qwen4-35B-A3B, 2026.

\bibitem[Guo et~al.(2017)Guo, Pleiss, Sun, and Weinberger]{guo2017calibration}
Chuan Guo, Geoff Pleiss, Yu~Sun, and Kilian~Q. Weinberger.
\newblock {On Calibration of Modern Neural Networks}.
\newblock In \emph{Proceedings of the International Conference on Machine
  Learning (ICML)}, 2017.
\newblock arXiv:1706.04599.

\bibitem[Gal{\'a}rraga et~al.(2013)Gal{\'a}rraga, Teflioudi, Hose, and
  Suchanek]{galarraga2013amie}
Luis~Antonio Gal{\'a}rraga, Christina Teflioudi, Katja Hose, and Fabian
  Suchanek.
\newblock {AMIE: Association Rule Mining under Incomplete Evidence in
  Ontological Knowledge Bases}.
\newblock In \emph{Proceedings of the International World Wide Web Conference
  (WWW)}, 2013.
\newblock \doi{10.1145/2488388.2488425}.

\bibitem[Cropper and Morel(2021)]{cropper2021popper}
Andrew Cropper and Rolf Morel.
\newblock {Learning Programs by Learning from Failures}.
\newblock \emph{Machine Learning}, 2021.
\newblock arXiv:2005.02259.

\bibitem[Lewis et~al.(2020)Lewis, Perez, Piktus, Petroni, Karpukhin, Goyal,
  K{\"u}ttler, Lewis, tau Yih, Rockt{\"a}schel, Riedel, and
  Kiela]{lewis2020rag}
Patrick Lewis, Ethan Perez, Aleksandra Piktus, Fabio Petroni, Vladimir
  Karpukhin, Naman Goyal, Heinrich K{\"u}ttler, Mike Lewis, Wen tau Yih, Tim
  Rockt{\"a}schel, Sebastian Riedel, and Douwe Kiela.
\newblock {Retrieval-Augmented Generation for Knowledge-Intensive NLP Tasks}.
\newblock In \emph{Advances in Neural Information Processing Systems
  (NeurIPS)}, 2020.
\newblock arXiv:2005.11401.

\bibitem[Kokaly et~al.(2017)]{kokaly2017usgs}
Raymond~F. Kokaly et~al.
\newblock {USGS Spectral Library Version 7}.
\newblock U.S. Geological Survey Data Series 1035, 2017.

\bibitem[Meerdink et~al.(2019)Meerdink, Hook, Roberts, and
  Abbott]{meerdink2019ecostress}
Susan~K. Meerdink, Simon~J. Hook, Dar~A. Roberts, and Elsa~A. Abbott.
\newblock {The ECOSTRESS Spectral Library Version 1.0}.
\newblock \emph{Remote Sensing of Environment}, 230, 2019.
\newblock \doi{10.1016/j.rse.2019.05.015}.

\end{thebibliography}
}

\end{document}